\documentclass[10pt,twocolumn,letterpaper]{article}
\usepackage[pagenumbers]{cvpr}
\usepackage{tikz}
\usetikzlibrary{arrows.meta,positioning,calc}

\tikzset{paperbox/.style={draw=black!65,rounded corners=2pt,fill=black!3,align=center,font=\small,inner sep=4pt},paperarrow/.style={-{Latex[length=2mm]},thick},supervision/.style={paperarrow,dashed,draw=BrickRed}}

\makeatletter
\renewcommand\paragraph{\@startsection{paragraph}{4}{\z@}%
  {.5em}{-1em}{\normalfont\normalsize\bfseries}}
\makeatother

\usepackage{multicol,float,pdflscape}
\definecolor{cvprblue}{rgb}{0.21,0.49,0.74}
\usepackage[breaklinks,colorlinks,allcolors=cvprblue]{hyperref}
\title{SkyVGGT: Joint Metric 3D Reconstruction\\from Aerial Images and Satellite Maps}
\author{Jingfeng Wang\quad Ganchao Liu\textsuperscript{*}\quad
Zikang Yang\quad Cheng Bi\quad Dandan Ma\\[3pt]
{\normalsize Northwestern Polytechnical University, China}\\
{\small \textsuperscript{*}Corresponding author: \href{mailto:liuganchao@nwpu.edu.cn}{\texttt{liuganchao@nwpu.edu.cn}}}}
\hypersetup{pdftitle={SkyVGGT: Joint Metric 3D Reconstruction from Aerial Images and Satellite Maps},pdfauthor={Jingfeng Wang, Ganchao Liu, Zikang Yang, Cheng Bi, Dandan Ma}}
\begin{document}
\raggedbottom
\setlength{\textfloatsep}{10pt plus 2pt minus 2pt}
\setlength{\dbltextfloatsep}{10pt plus 2pt minus 2pt}
\setlength{\floatsep}{8pt plus 2pt minus 2pt}
\setlength{\dblfloatsep}{8pt plus 2pt minus 2pt}
\maketitle
\begin{abstract}
Joint urban reconstruction from aerial images and satellite maps requires surface geometry and consistent placement in a common metric frame. Ground alignment in terrain-corrected maps leaves height-dependent building displacement, complicating association across imaging geometries. We present SkyVGGT and its paired benchmark, AeroSat3D. Building on Sat3D satellite observations and labels, we register separately acquired rendered aerial views, their cameras and surfaces at $1{,}838$ locations in four cities. SkyVGGT adapts early features separately to each modality, shares later geometric reasoning, and connects perspective aerial geometry to a height--displacement satellite surface through a fitted bridge. Satellite ground sampling distance supplies physical scale. We evaluate shape, placement and metric accuracy with $1/2/4/6$ aerial views on the Seattle test set. Across $881$ real satellite observations with two aerial inputs, SkyVGGT reduces satellite-shape and common metric errors by $58.7\%$ and $26.9\%$ relative to direct point-cloud regression with the same backbone and training budget. Common metric error is $22.1\%$ lower than independent expert reconstruction followed by predicted-correspondence registration. View-count, real-observation and controlled-projection studies characterize how cross-modal benefits depend on input evidence and visible surfaces. We will soon make the SkyVGGT inference code, model weights, and AeroSat3D dataset publicly available.
\end{abstract}

\section{Introduction}\label{sec:intro}
\begin{figure*}[t]
\centering
\includegraphics[width=\textwidth,trim=16bp 35bp 0bp 39bp,clip]{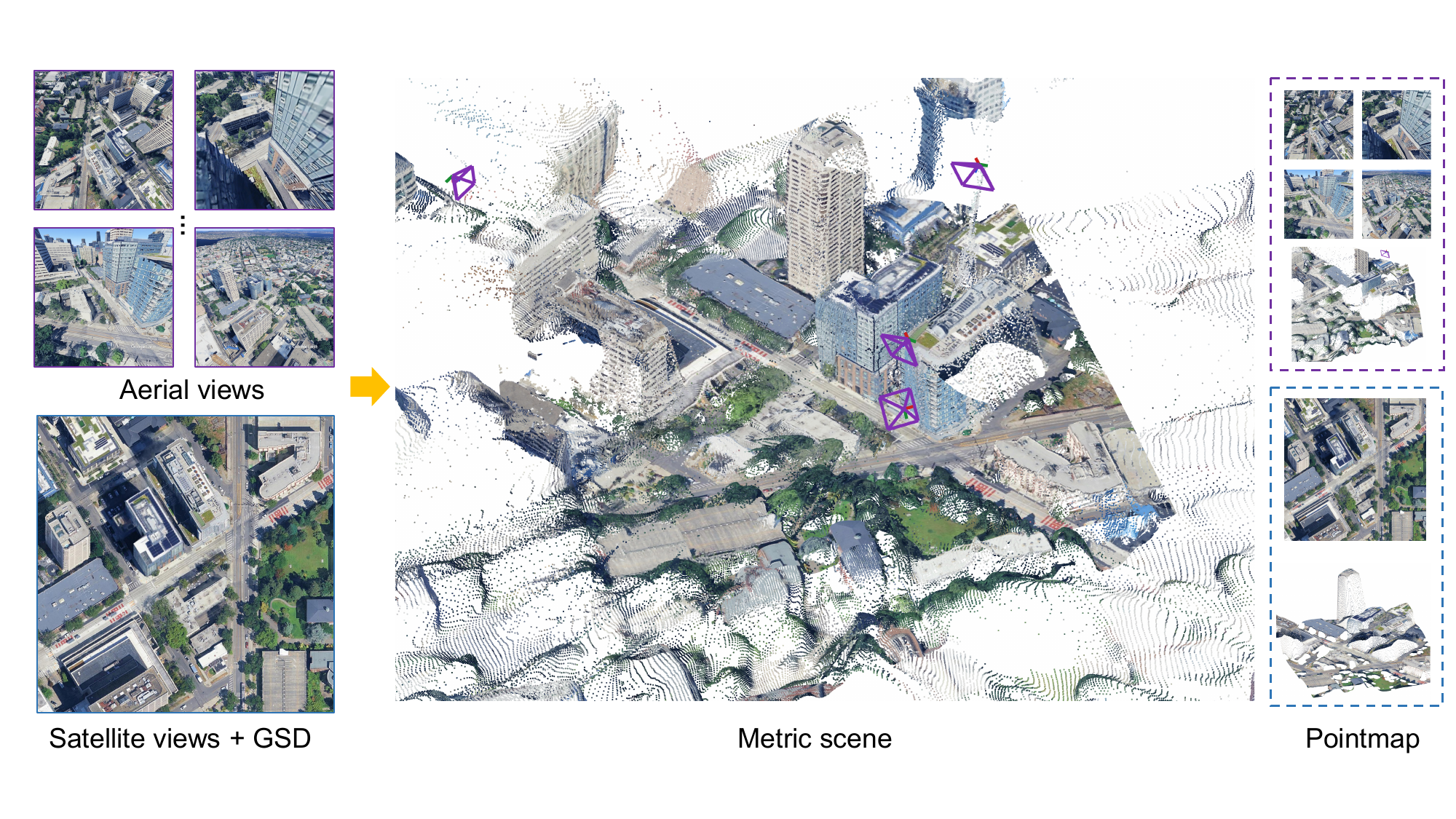}
\caption{\textbf{Joint aerial--satellite reconstruction.} Aerial views and a satellite map are shown on the left. The central scene illustrates common-frame geometry with aerial camera frusta; the right panels show the aerial and satellite observations with their corresponding geometry. Known satellite GSD supplies the physical scale.}\label{fig:overview}
\end{figure*}

Consider reconstructing an urban area from a few aerial views and an available satellite map. Aerial images provide perspective cues from different viewpoints; the map provides a complementary overhead observation with known ground sampling distance (GSD). The goal is to recover their visible surfaces and aerial cameras in one metric scene (Fig.~\ref{fig:overview}). This requires both surface shape and consistent cross-modal placement: independently plausible point clouds can still describe incompatible scenes.

Feed-forward geometry models~\cite{dust3r,vggt,omega,pi3,mapanything} and cross-view systems~\cite{cross3r,sky2ground,xvggt} provide foundations for this task. Real map imagery introduces a specific geometric obstacle. Terrain orthorectification aligns a reference ground surface, while elevated roofs can remain displaced~\cite{trueortho}. Their image locations depend on height and acquisition direction, even when the buildings are stationary. Across observations, these displacements change together with appearance and visibility. Joint reconstruction must associate map pixels with the correct surfaces before placing them alongside the aerial geometry.

We establish this paired supervision through AeroSat3D, an extension of Sat3D's real satellite imagery and per-pixel metric point-cloud labels~\cite{sat3d}. At $1{,}838$ locations, we acquire multi-view Earth Studio images, reconstruct their cameras and surfaces, and align the aerial scenes to Sat3D geometry. After manual screening, both modalities have point-cloud annotations in a common metric reference. This makes satellite placement relative to aerial cameras measurable alongside surface shape. The same aerial views can also be paired with different real satellite observations to study reconstruction changes under observation replacement.

SkyVGGT uses this supervision to learn two complementary predictions: local surface geometry suited to each imaging model, and the relative placement needed to assemble a common scene. Native aerial camera/depth predictions preserve perspective geometry; a height--displacement satellite surface preserves the map's pixel-to-surface relation. A shared coordinate decoder predicts placement, a geometric bridge connects the satellite surface to the first aerial camera frame, and GSD sets metric scale. The bridge thus links a physically scaled local map to a perspective reconstruction whose scale must be recovered.

Across $881$ real Seattle observations, SkyVGGT reduces common metric error from $9.85$ to $7.67$~m relative to independent expert reconstruction followed by predicted-correspondence registration. Against direct point-cloud regression with the same backbone and budget, satellite-shape and common metric errors decrease by $58.7\%$ and $26.9\%$. Independent expert comparisons and paired solo/joint evaluation reveal how the gains depend on aerial evidence, satellite observation and spatial support. Our contributions are: \textbf{(i)} a registered scene resource extending Sat3D with aerial cameras, surfaces and dense cross-modal geometric associations; \textbf{(ii)} a geometry-adapted system for common metric surfaces and aerial cameras; and \textbf{(iii)} a benchmark measuring cross-modal placement, joint-input gains and sensitivity to real observations.

\section{Related Work}\label{sec:related}
\paragraph{Cross-view geometric data and benchmarks.} Reconstruction datasets obtain geometric supervision from image-based reconstruction, rendering, or registered laser scans~\cite{megadepth,blendedmvs,eth3d}, with urban datasets expanding coverage to aerial capture and city-scale simulation~\cite{urbanscene3d,matrixcity}. Pairing observations across altitudes further enables aerial--ground and satellite--aerial modeling~\cite{aerialmegadepth,sky2ground}. SkyReg provides drone--satellite pairs with depth, cameras and pixel-wise geographic labels~\cite{skyreg}. AeroSat3D extends Sat3D~\cite{sat3d} by registering aerial cameras and surfaces to its satellite imagery and metric point-cloud labels. The supplementary material describes the paired observations. These associations support evaluation of cross-modal placement and reconstruction changes under replacement of the satellite observation.

\paragraph{Cross-view joint reconstruction.} Pointmap and camera prediction provide a basis for learned multi-view geometry~\cite{dust3r,mast3r,vggt,omega,pi3,mapanything}. Memory-based models extend reconstruction across sequential observations~\cite{spann3r,cut3r}. With satellite inputs, reconstruction methods range from using maps as metric or geographic anchors~\cite{satellite_metric,xvggt} to jointly estimating surfaces across satellite, aerial and ground views~\cite{cross3r,sky2ground}. Geometry can also serve registration: SkyReg uses predicted pointmaps to map aerial pixels to geographic coordinates and evaluates geodetic accuracy~\cite{skyreg}. Our task evaluates the reconstructed aerial and satellite surfaces and aerial cameras in one metric frame, separating local shape from cross-modal placement.

\paragraph{Satellite map geometry.} Satellite reconstruction must account for both imaging geometry and changes across observations. Rational polynomial camera (RPC) models support stereo, feed-forward reconstruction and geometry-aware foundation-model adaptation~\cite{satmvs,georay,eovggt,sat3r}, while geolocation correction refines sensor pointing~\cite{satbundle}. Radiance-field and generalizable Gaussian approaches address illumination and transient scene changes in multi-date imagery~\cite{satnerf,eonerf,skysplat}. For terrain-corrected maps, elevated structures can remain displaced after the reference ground is aligned~\cite{trueortho}. Local affine approximations and height--displacement representations describe this residual parallax~\cite{satellite_affine,geocentric2020,geocentric_wild}. SkyVGGT uses the height--displacement representation underlying Sat3D's satellite labels and connects the resulting surface to perspective aerial reconstruction in the first aerial camera frame.

\section{AeroSat3D: Joint Reconstruction Data}\label{sec:data}
Sat3D, introduced in MapLift~\cite{sat3d}, provides real satellite maps from multiple locations and dates with per-pixel 3D annotations at metric scale. AeroSat3D extends this resource with multi-view aerial images acquired at the same locations. We reconstruct the aerial scenes, align them to Sat3D geometry and manually remove spatially inconsistent scenes. The resulting pairs provide aerial and satellite pointmaps in a common metric coordinate system (Fig.~\ref{fig:data_sketch}). Details of the underlying Sat3D resource are provided in the supplementary material.
\begin{figure*}[t]
\centering
\includegraphics[width=\textwidth,trim=138bp 84bp 146bp 68bp,clip]{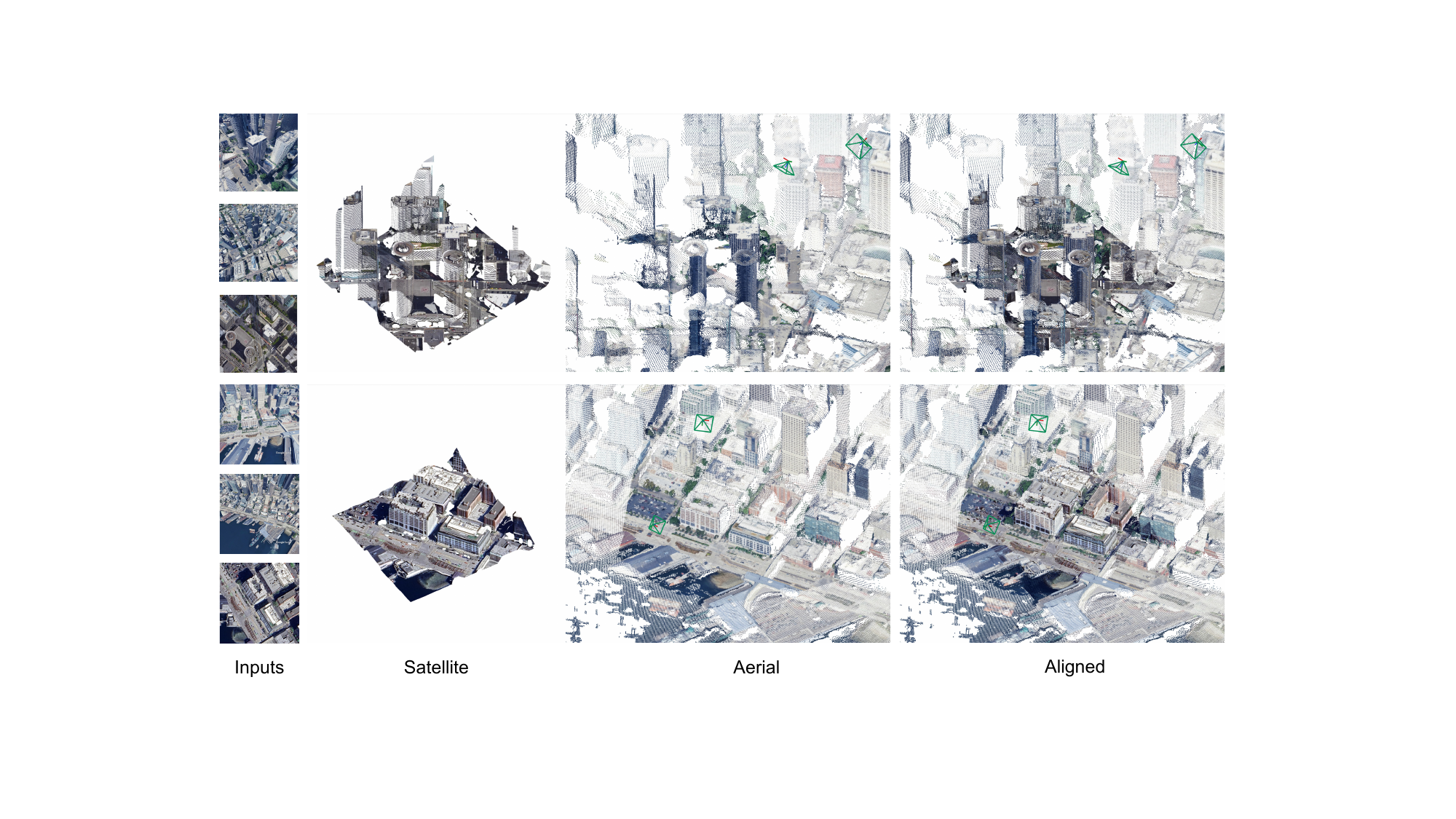}
\caption{\textbf{Paired examples in AeroSat3D.} Each row shows input images, satellite geometry, aerial geometry and their common-scene overlay. The added aerial reconstructions are aligned to Sat3D's metric point-cloud labels, giving both modalities a common scene reference.}\label{fig:data_sketch}
\end{figure*}

\paragraph{Task.} Given aerial images, one satellite map of the same scene and satellite GSD in meters per pixel, we predict a dense metric pointmap (a per-pixel 3D point cloud) for every image and aerial camera intrinsics $K_i$ and extrinsics $(R_i,t_i)$. Following VGGT~\cite{vggt}, all points lie in the first aerial camera frame, with $R_1=I$ and $t_1=0$. Their union reconstructs the observed surfaces; the principal point is fixed at the image center.\label{sec:task}

\subsection{Imaging geometry}\label{sec:geometry}
\begin{figure}[t]
\centering
\includegraphics[width=\linewidth,trim=101bp 39bp 223bp 22bp,clip]{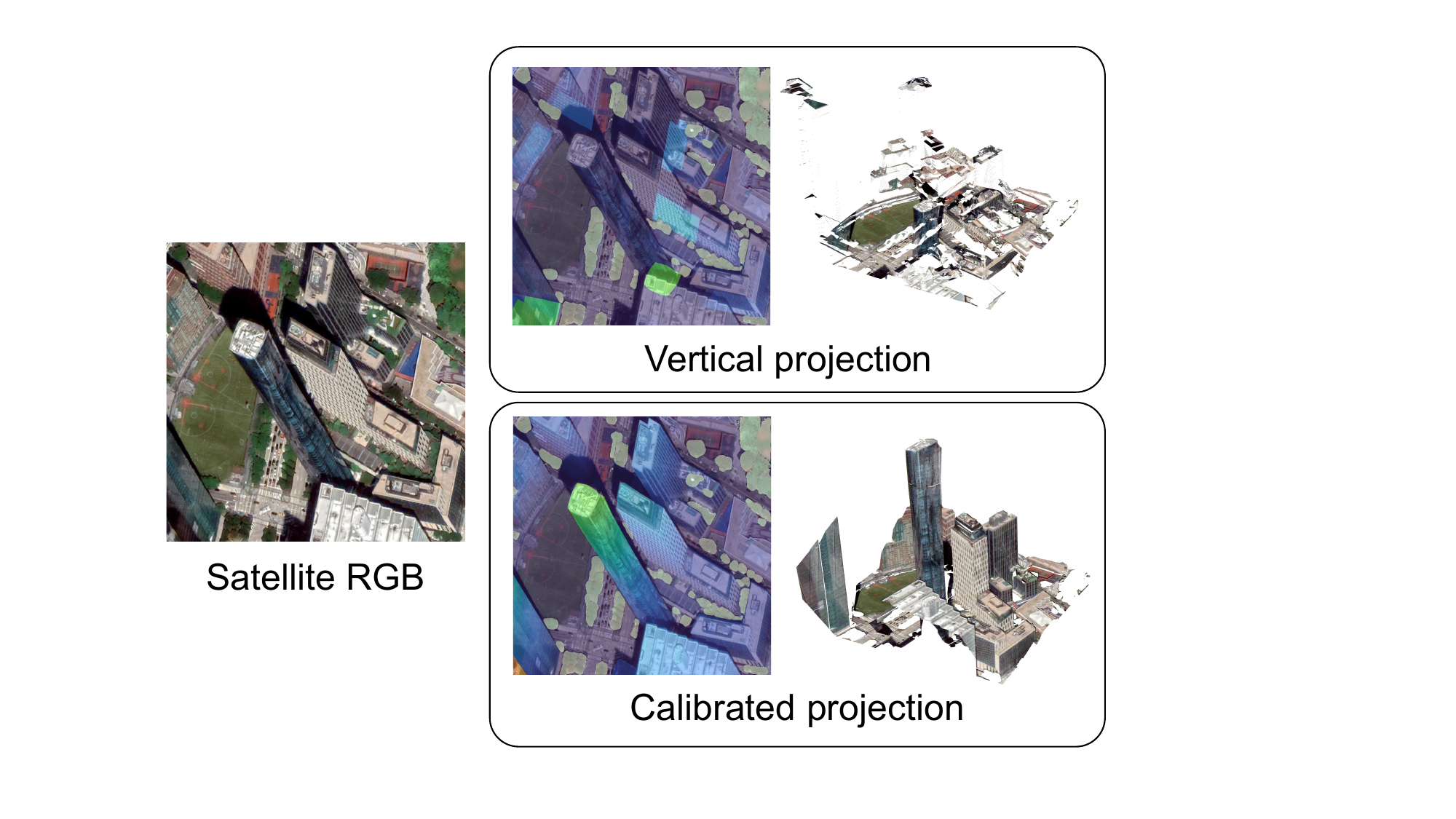}
\caption{\textbf{Vertical versus calibrated projection.} Satellite RGB is shown on the left; height overlays and point clouds under vertical and calibrated projection are shown in the top and bottom rows on the right. The two projections generate geometry labels for the same RGB, whose elevated structures retain height-dependent displacement.}\label{fig:calibration_slot}
\end{figure}

\paragraph{Aerial images.} Central projection gives $X_i(v)=R_i^\top(D_i(v)K_i^{-1}\tilde v-t_i)$, where $v$ is a pixel, $\tilde v$ its homogeneous coordinate, $D_i$ camera-axis depth, and $K_i,R_i,t_i$ the intrinsics and world-to-camera rotation and translation for view $i$. The output reference is the first aerial camera.
\paragraph{Satellite maps.} In local map coordinates, a parallel-projection model~\cite{satellite_affine,geocentric_wild} gives $g=(x,y)+Hq_v$, where $(x,y,z)$ is a surface point, $g$ the pixel's GSD-derived map coordinate, and $H=z-z_0$ its vertical height above a horizontal reference $z_0$. The dimensionless vector $q_v=(\cos\phi,\sin\phi)\tan\theta$ encodes the surface-to-image displacement direction $\phi$ and effective tilt $\theta$ from vertical. Thus ground points have no height-dependent shift, while elevated points do: a vertical projection cannot reproduce the displaced roof locations (Fig.~\ref{fig:calibration_slot}). The method uses a plane-normal height convention, related to this vertical convention in Sec.~\ref{sec:method}.

\paragraph{Effect of projection tilt.} On $72$ satellite maps at $24$ locations in four cities, we keep the mesh, ground alignment, GSD, crop center and tree mask fixed and set only the projection tilt to zero. Relative to the current calibrated labels, the high-rise group has a pixel-displacement $90$th percentile of $61.60$~px, a mean absolute height difference of $12.26$~m and a same-pixel three-dimensional point-distance $90$th percentile of $41.84$~m. This comparison motivates retaining per-image tilt when labeling RGB images with building displacement. Group definitions, aggregation and results are provided in the supplementary material.

\subsection{Paired scene construction}
\paragraph{Aerial acquisition and reconstruction.} At Sat3D locations in New York, Chicago, San Francisco and Seattle, we sample Google Earth Studio~\cite{earthstudio} views with varying altitude, viewing direction and field of view. COLMAP~\cite{colmap_sfm,colmap_mvs} reconstructs the scene point cloud, cameras and depths. Depth-consistency checks and sky masking retain valid depth supervision. The paired collection contains $58{,}105$ aerial images and $22{,}233$ real satellite observations at $1{,}838$ locations (Table~\ref{tab:dataset_comparison}).
\begin{table}[t]
\caption{Observation counts. Satellite: inherited real observations for AeroSat3D; synthetic views for Sky2Ground. $\dagger$ counts image uses in samples, not unique images; $\ddagger$ is derived from reported per-site counts. Area definitions and extents differ; details are in the supplementary material.}\label{tab:dataset_comparison}
\centering\small
\setlength{\tabcolsep}{3pt}
\begin{tabular}{@{}lrrr@{}}\toprule
Dataset & Areas & Aerial images & Satellite\\\midrule
AerialMegaDepth~\cite{aerialmegadepth} & $137$ & $82{,}220$ & ---\\
CrossGeo~\cite{cross3r} & $85$ & $92{,}604^{\dagger}$ & $92{,}604^{\dagger}$\\
Sky2Ground~\cite{sky2ground} & $51$ & $61{,}200^{\ddagger}$ & $6{,}120^{\ddagger}$\\
\textbf{AeroSat3D} & $\mathbf{1{,}838}$ & $\mathbf{58{,}105}$ & $\mathbf{22{,}233}$\\
\bottomrule\end{tabular}

\end{table}

\paragraph{Alignment and screening.} We register each reconstructed aerial scene to the Sat3D point cloud with a scene-level similarity transform, Sim(3), bringing both modalities into common coordinates and metric scale. Manual inspection removes scenes whose spatial structure remains inconsistent across the two sources. The retained scenes associate aerial images, cameras and per-pixel surface geometry with the existing satellite maps and their point-cloud labels. All observations can then be expressed in the selected first aerial camera frame for joint supervision.

\paragraph{Geometric consistency.} We compare the aerial COLMAP point cloud with the triangle mesh representing Sat3D's satellite-map geometry. Up to $20{,}000$ points per location are withheld from iterative closest point (ICP) fitting and evaluated by their nearest distances to mesh triangles. After registration, the median of location-level median distances decreases from $0.848$ to $0.302$~m, supporting geometric consistency between the two modalities. The measurement protocol, per-city results and label coverage are provided in the supplementary material.

\subsection{Research capabilities}
The common reference supports training and evaluating joint reconstruction: both modalities' surface shape, satellite placement relative to aerial cameras, and absolute scene scale can be measured together. Varying the number and overlap of aerial views also makes it possible to study when one modality improves reconstruction of the other.

The same aerial set can be paired with different real satellite observations: $1{,}831$ locations have multiple maps, with a median of $12$ maps over all locations. Holding aerial inputs fixed while replacing the satellite image measures sensitivity to changes in appearance, effective projection and visibility. Section~\ref{sec:experiments} evaluates these capabilities on the Seattle test set; controlled projection provides a complementary test with fixed scene and appearance.

\section{SkyVGGT: Joint Reconstruction}\label{sec:method}
\begin{figure*}[t]
\centering
\includegraphics[width=\textwidth,trim=18bp 179bp 20bp 158bp,clip]{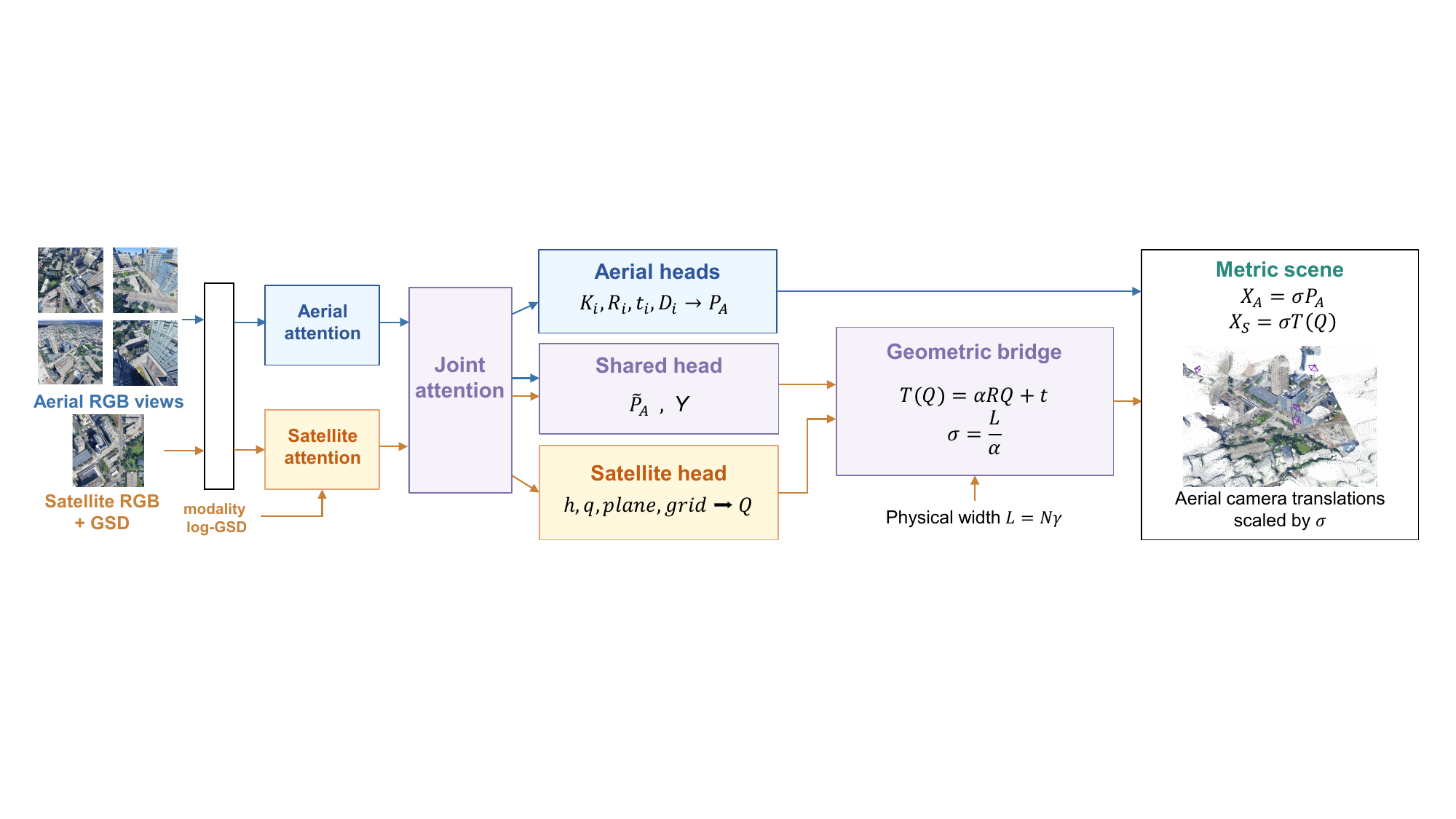}
\caption{\textbf{SkyVGGT architecture.} The shared image encoder (left vertical block) is frozen. Aerial and satellite attention use independent weights for the first $12$ Transformer stages; joint attention shares the remaining $12$. Each stage contains frame and inter-frame blocks. Native aerial heads predict cameras and depth. The shared head produces auxiliary aerial points $\widetilde P_A$ and satellite coordinates $Y$; only $Y$ enters the bridge with the structured satellite surface $Q$. The fit yields $T(Q)=\alpha RQ+t$ and metric multiplier $\sigma=L/\alpha$. All post-encoder weights train; the objectives are defined in Sec.~\ref{sec:method}.}\label{fig:method_sketch}
\end{figure*}

SkyVGGT separates local surface recovery from cross-modal placement. Perspective cameras and depth describe aerial geometry; the height--displacement representation underlying Sat3D's labels describes the satellite surface. A shared pointmap decoder and predicted bridge connect these surfaces to solve the common metric task in Sec.~\ref{sec:task}.

\subsection{Joint features and local geometry}
We initialize from VGGT-$\Omega$~\cite{omega} and keep its image encoder frozen. The first $12$ Transformer stages use independent aerial and satellite weights, each including a within-frame and an inter-frame block. The remaining $12$ stages share weights and exchange information across modalities. Both prefixes start from the same pretrained weights; we fine-tune all post-encoder Transformer weights and output heads. Satellite tokens receive modality and log-GSD embeddings. Native camera and depth heads produce aerial points $P_A$, while one shared decoder predicts auxiliary pointmaps for both modalities.

The satellite head predicts height $h$ normal to a ground plane, a per-image projection vector $q$, and the plane itself. Heights and local coordinates are normalized by the physical crop width $L=N\gamma$, where $N$ is the source pixel width and $\gamma$ its GSD. Above the $1$~m plane-normal height gate, $d=hq$ gives the normalized horizontal displacement and $Q_{xy}=\beta-d$ recovers surface coordinates from the known map grid $\beta$. Near-ground displacement is zero under the label convention. The plane and $h$ determine the vertical coordinate, completing the local pointmap $Q$ with metric form $LQ$. For a ground-plane unit normal with vertical component $n_z>0$, vertical height is $h/n_z$ and the equivalent coefficient in Sec.~\ref{sec:geometry} is $q_v=n_zq$. Horizontal ground gives $q_v=q$; the full conversion is in the supplementary material.

\subsection{Common coordinates and metric scale}
The shared decoder predicts pointmaps in a normalized first-aerial-camera frame. Its satellite output $Y$ provides placement, while $Q$ represents local surface geometry. Reweighting classical similarity fits~\cite{umeyama} on same-pixel pairs $(Q,Y)$ yields a robust transform $T(Q)=\alpha RQ+t$ with positive scale $\alpha$, where $R,t$ are the local-to-aerial rotation and translation, distinct from camera extrinsics $R_i,t_i$. Since one local unit represents $L$ meters and maps to $\alpha$ camera-frame units, the metric multiplier is $\sigma=L/\alpha$.

The final outputs are $X_A=\sigma P_A$ and $X_S=\sigma T(Q)$; aerial camera translations also scale by $\sigma$. Thus the satellite output uses the structured surface, positioned by the shared prediction. The fit is differentiable and uses predicted points at inference. Satellite-only input returns $LQ$ in the local map frame; aerial-only input has no satellite scale anchor.

\subsection{Training objective}
We optimize $\mathcal{L}=\mathcal{L}_A+\mathcal{L}_S+\mathcal{L}_B$, where each group is a weighted sum defined below; aerial-only inputs use $\mathcal{L}_A$. Auxiliary regression uses $\mathcal{L}_{\rm reg}(U,V)=\langle\rho(U-V)\rangle$, with Charbonnier penalty $\rho(r)=\sqrt{r^2+10^{-6}}-10^{-3}$. Brackets average over coordinates and valid support. A star denotes ground truth (GT), $U,V$ are predicted and target arrays, and $\operatorname{sg}$ stops gradients. Full weights, normalization and reduction rules are specified in the supplementary material.

\paragraph{Aerial geometry.} We retain the VGGT-$\Omega$ objective~\cite{omega} for cameras, depth, depth-unprojected points and aerial-track consistency. The auxiliary aerial pointmap $\widetilde P_A$ additionally receives GT supervision $\mathcal{L}_{\rm reg}(\widetilde P_A,P_A^*)$ and consistency supervision $\mathcal{L}_{\rm reg}(\widetilde P_A,\operatorname{sg}P_A)$. The latter uses native camera/depth points as a detached teacher; the native branch remains the final aerial output.

\paragraph{Satellite surfaces.} The same regression supervises $Q,h,d,Y$ against their labels, while $q$ uses SmoothL1. Placed-point supervision $\mathcal{L}_{\rm placed}=\mathcal{L}_{\rm reg}(T(Q),Y^*)$ constrains the reconstructed surface in the shared frame. To supervise surface orientation, we use $\mathcal{L}_{\rm n}=\langle1-n\cdot n^*\rangle$, where $n,n^*$ are predicted and target unit normals from adjacent pixel triangles. This normal term applies to $Q$, $Y$ and the auxiliary aerial pointmap.

\paragraph{Coordinate bridge.} We enforce full-grid agreement through $\mathcal{L}_{\rm same}=\mathcal{L}_{\rm reg}(T(Q),Y)$ and directly supervise the fitted rotation, translation and log scale against their GT transforms. These terms connect local surface geometry to shared placement through the differentiable fit.

\section{Benchmark and Experiments}\label{sec:experiments}
We evaluate common metric reconstruction and aerial camera recovery, then examine how joint-input gains depend on aerial evidence and satellite observations.
\begin{table*}[t]
\caption{\textbf{Common metric reconstruction and camera recovery.} Fixed $2$A+$1$S, $100$ Seattle locations and $881$ satellite observations; location-equal means. Pose AUC uses a $5^\circ$ threshold on a $0$--$100$ scale; $E_f$ is relative focal error (\%). The last three systems share the backbone and training budget. Independent experts use matched modality exposure. U: unsupported output. Best: \textbf{bold}; second: \underline{underlined}.}\label{tab:dual_main}
\centering\small\setlength{\tabcolsep}{5pt}
\begin{tabular}{@{}lrrrrrr@{}}\toprule
& \multicolumn{4}{c}{Reconstruction error (m) $\downarrow$} & \multicolumn{2}{c}{Aerial cameras}\\\cmidrule(lr){2-5}\cmidrule(lr){6-7} Model & $E_A$ & $E_S$ & $E_{S|A}$ & $E_R$ & Pose AUC@$5^\circ$ $\uparrow$ & Focal $E_f$ (\%) $\downarrow$\\\midrule
VGGT-$\Omega$ & 14.56 & 8.20 & 32.83 & U & 37.79 & 9.67\\
$\pi^3$ & 43.70 & 9.33 & 90.90 & U & 30.94 & U\\
VGGT & 46.31 & 9.91 & 75.60 & U & 22.32 & 15.27\\
DA3 & 33.18 & 10.57 & 133.71 & U & 32.94 & 11.87\\
MapAnything & 33.88 & 10.00 & 88.12 & 113.37 & 20.11 & U\\
AerialMegaDepth--DUSt3R & 16.97 & 9.23 & 22.02 & U & 55.52 & 5.88\\
\midrule
Independent experts + registration & 10.57 & 5.09 & 19.89 & 9.85 & 75.11 & 1.99\\
\midrule
Direct point-cloud regression & \underline{10.05} & 9.30 & 11.87 & 10.50 & \textbf{78.68} & 1.79\\
Direct transform regression & 10.07 & \textbf{3.76} & \underline{8.41} & \underline{8.12} & 77.39 & \underline{1.77}\\
\textbf{SkyVGGT} & \textbf{10.00} & \underline{3.85} & \textbf{7.57} & \textbf{7.67} & \underline{78.51} & \textbf{1.69}\\
\bottomrule\end{tabular}
\end{table*}

\subsection{Evaluation setup}
\paragraph{Geographic split and inputs.}
We train and validate on $1{,}258/71$ locations in New York, Chicago and San Francisco, and test on $100$ Seattle locations. Source-city spatial guards and frame whitelists separate training and validation support. We write $n$A+$m$S for $n$ aerial and $m$ satellite images; $n$A and $m$S denote solo input. These test locations provide $881$ real satellite observations, evaluated one at a time with nested $1/2/4/6$ aerial views. The $1/2/4$A inputs use frozen low-covisibility groups; $6$A retains $4$A and adds two connected eligible views. The first camera and existing order stay fixed. All models share labels and a full-image $256\times256$ scoring grid, with predictions sampled at ground-truth-valid pixels.

\paragraph{Systems and training.}
Pretrained RGB-only references are VGGT-$\Omega$~\cite{omega}, VGGT~\cite{vggt}, $\pi^3$~\cite{pi3}, Depth Anything 3 (DA3, GIANT-1.1)~\cite{depthanything3}, MapAnything~\cite{mapanything} and AerialMegaDepth--DUSt3R~\cite{aerialmegadepth,dust3r}.\footnote{Pretrained checkpoints for Cross3R~\cite{cross3r} and SkyNet~\cite{sky2ground} were not publicly available at the time of evaluation.} SkyVGGT freezes the image encoder and fine-tunes its independent modality prefixes, shared suffix and output heads for $6{,}000$ updates of $32$ groups. Every training group contains aerial input: $1/2/4$A with probabilities $25/50/25\%$, satellite presence of $90\%$, and real/synthetic satellite proportions of $75/25\%$. Two controls share this backbone, initialization and budget: direct point-cloud regression replaces structured satellite geometry with free coordinates and a metric-scale head; direct transform regression retains the structured surface and replaces the fitted bridge.

Independent aerial (UA) and satellite (US) experts use the corresponding single-modality paths, original initialization and full post-encoder fine-tuning. Their $6{,}000/5{,}400$ updates match the joint model's $432{,}000/172{,}800$ aerial/satellite exposures. They also form an independent reconstruction pipeline: RoMa v2~\cite{romav2} matches RGB inputs, and robust predicted-point registration estimates one common Sim(3). Registration uses predicted geometry and GSD; ground truth is used for subsequent scoring.

\paragraph{Metrics and aggregation.}
$E_A,E_S$ measure point error after a similarity transformation, Sim(3), fitted separately per modality. $E_{S|A}$ scores satellite points under the aerial-fitted transform, retaining cross-modal placement errors. $E_R$ uses one shared rigid transformation, SE(3), preserving predicted metric scale and weighting modalities equally. Together, these protocols evaluate surface shape, cross-modal placement and metric reconstruction. Pose AUC@$5^\circ$ summarizes the larger relative rotation and translation-direction error; focal error averages the absolute relative errors of $f_x,f_y$. We average observations within locations, then locations equally. Same-count solo/joint comparisons fix images and valid support; across aerial counts, aerial scores cover all supplied views.

\subsection{Reconstructing a common metric scene}
\begin{figure*}[t]\centering
\includegraphics[width=\textwidth,trim=215bp 83bp 288bp 47bp,clip]{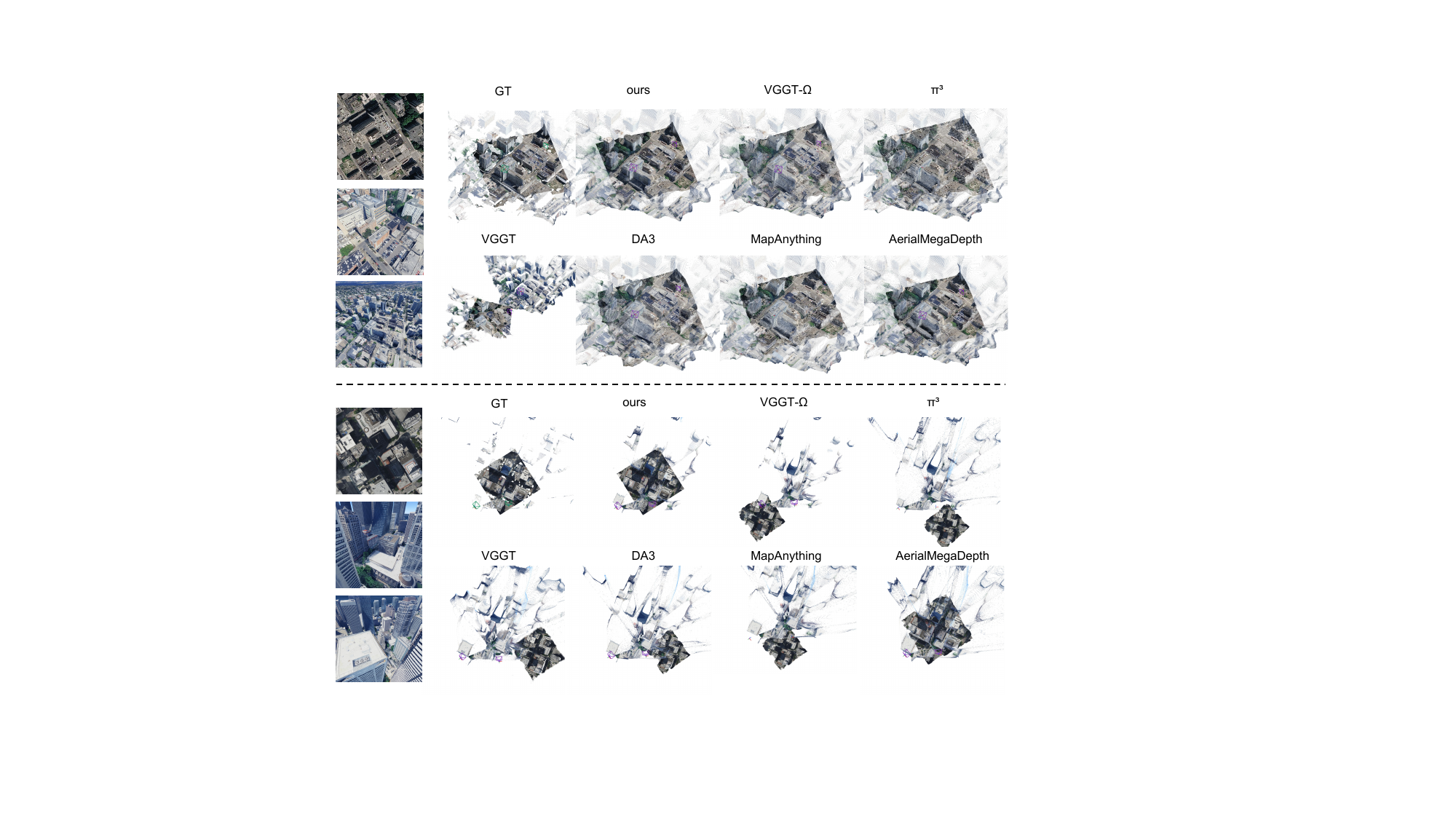}
\caption{\textbf{Qualitative aerial--satellite reconstruction.} Two scenes with one satellite and two aerial images (left strips), followed by GT, SkyVGGT (ours) and six pretrained baselines. AerialMegaDepth denotes its DUSt3R variant.}\label{fig:joint_common}
\end{figure*}

\paragraph{Shape and placement expose different difficulties.}
With $2$A+$1$S, VGGT-$\Omega$ has satellite-shape error $8.20$~m after independent alignment, but $32.83$~m under the aerial transform; DA3 gives $10.57$ and $133.71$~m (Table~\ref{tab:dual_main}). SkyVGGT achieves $3.85/7.57$~m under these protocols. Its common metric error is $7.67$~m, compared with MapAnything's native $113.37$~m. The task therefore tests both local reconstruction and the compatibility of the two surfaces in one scene. Figure~\ref{fig:joint_common} visualizes the building geometry and surface placement in two scenes.

\paragraph{Independent reconstruction followed by registration.}
Compared with fully fine-tuned UA/US reconstruction followed by registration, SkyVGGT reduces common metric error from $9.85$ to $7.67$~m ($22.1\%$), with lower error at $76$ of the $100$ locations. Satellite placement improves from $19.89$ to $7.57$~m in mean, from $7.87$ to $6.75$~m in location median, and from $17.88$ to $12.56$~m in location P90. Joint reconstruction therefore improves both surface estimation and common placement over independently reconstructed and registered surfaces.

\paragraph{Structured geometry versus direct point-cloud regression.}
With the same dual-branch backbone and training budget, SkyVGGT lowers satellite-shape error from $9.30$ to $3.85$~m ($58.7\%$), placement error from $11.87$ to $7.57$~m, and common metric error from $10.50$ to $7.67$~m ($26.9\%$). Satellite shape improves at all $100$ locations and common metric accuracy at $94$. The independently aligned shape gain demonstrates better surface reconstruction beyond scale recovery. The advantage persists across aerial view counts.

\begin{table*}[t]
\caption{\textbf{View count, expert references and joint-input gains.} Joint denotes SkyVGGT on $n$A+$1$S; UA/US use $n$A/$1$S, corresponding single-modality paths, full post-encoder fine-tuning and matched modality exposure. The rightmost gains compare SkyVGGT with its own $n$A/$1$S inference using $100(1-E_{\mathrm{joint}}/E_{\mathrm{solo}})$. Each reference comparison matches modality inputs and valid support. Scores weight $100$ locations equally over the same $881$ satellite observations and nested aerial groups. Within each row and modality, best/second expert--joint errors are \textbf{bold}/\underline{underlined}.}\label{tab:dual_views}
\centering\small\setlength{\tabcolsep}{3pt}
\begin{tabular}{@{}lrrrrrrrr@{}}\toprule
& \multicolumn{2}{c}{Aerial $E_A$ (m) $\downarrow$} & \multicolumn{2}{c}{Satellite $E_S$ (m) $\downarrow$} & \multicolumn{2}{c}{Joint scene (m) $\downarrow$} & \multicolumn{2}{c}{Gain vs. own solo (\%) $\uparrow$}\\\cmidrule(lr){2-3}\cmidrule(lr){4-5}\cmidrule(lr){6-7}\cmidrule(lr){8-9} Input & UA & Joint & US & Joint & $E_{S|A}$ & $E_R$ & Aerial & Satellite\\\midrule
1A+1S & \underline{13.04} & \textbf{11.60} & \underline{5.09} & \textbf{4.22} & 9.11 & 9.67 & 12.86 & 37.68\\
2A+1S & \underline{10.57} & \textbf{10.00} & \underline{5.09} & \textbf{3.85} & 7.57 & 7.67 & 4.93 & 43.26\\
4A+1S & \underline{9.14} & \textbf{9.06} & \underline{5.09} & \textbf{3.53} & 6.55 & 6.89 & 0.50 & 47.92\\
6A+1S & \underline{8.08} & \textbf{8.07} & \underline{5.09} & \textbf{3.46} & 5.94 & 6.26 & 0.48 & 48.99\\
\bottomrule\end{tabular}
\end{table*}

\begin{table}[t]
\caption{\textbf{Coordinate-bridge control.} Direct transform regression (Regress) versus geometric fitting (Fit) with the matched dual-branch backbone. Both retain the structured surface and train for $6000$ updates. Errors in meters; lower is better. Within each row and metric, best/second are \textbf{bold}/\underline{underlined}.}\label{tab:bridge_placement}
\centering\small\setlength{\tabcolsep}{4pt}
\begin{tabular}{@{}lrrrr@{}}\toprule
& \multicolumn{2}{c}{$E_{S|A}$ (m)} & \multicolumn{2}{c}{$E_R$ (m)}\\
Input & Regress & Fit & Regress & Fit\\\midrule
1A+1S & \underline{9.83} & \textbf{9.11} & \underline{10.41} & \textbf{9.67}\\
2A+1S & \underline{8.41} & \textbf{7.57} & \underline{8.12} & \textbf{7.67}\\
4A+1S & \underline{7.43} & \textbf{6.55} & \underline{7.59} & \textbf{6.89}\\
6A+1S & \underline{7.00} & \textbf{5.94} & \underline{6.95} & \textbf{6.26}\\
\bottomrule\end{tabular}

\end{table}

\paragraph{Fitting the coordinate bridge.}
Replacing the fitted bridge with direct transform regression retains the backbone, structured satellite surface and geometry supervision. Across $1/2/4/6$A+$1$S, fitting reduces $E_{S|A}$ by $7.3$--$15.2\%$ and $E_R$ by $5.5$--$9.9\%$ (Table~\ref{tab:bridge_placement}). It lowers $E_R$ at $75$--$76$ of the $100$ locations in every setting. Fitting the predicted pointmaps therefore improves common placement across aerial view counts.

\subsection{Benefits of joint reconstruction}
\paragraph{Comparison with independently trained experts.}
Relative to UA/US, joint reconstruction reduces aerial/satellite shape errors by $11.05/17.00\%$ with $1$A+$1$S and $5.40/24.42\%$ with $2$A+$1$S (Table~\ref{tab:dual_views}). With $4/6$ aerial views, satellite gains reach $30.63/32.05\%$, while aerial mean errors remain close to UA. Bidirectional gains are most pronounced with sparse aerial evidence; additional aerial views increasingly constrain satellite reconstruction.

\paragraph{Aerial camera recovery.}
With $2$A+$1$S, SkyVGGT achieves pose AUC@$5^\circ$ of $78.51$ and focal error of $1.69\%$, compared with $75.11$ and $1.99\%$ for UA on the same two aerial views (Table~\ref{tab:dual_main}). Joint reconstruction improves both aerial surface accuracy and camera estimates in this two-view setting.

\paragraph{View count and fixed-checkpoint input response.}
With $1/2/4/6$ aerial views, satellite-shape error decreases to $4.22/3.85/3.53/3.46$~m and common metric error to $9.67/7.67/6.89/6.26$~m (Table~\ref{tab:dual_views}). The rightmost columns quantify gains relative to the same checkpoint's solo inference: at $2$A+$1$S, its aerial/satellite errors are $4.93/43.26\%$ lower. The six-view setting extends beyond the $1/2/4$ aerial counts used in training.

\subsection{Sensitivity to satellite observations}
\paragraph{Replacing the satellite observation.}
Keeping the aerial group fixed while replacing the satellite image varies appearance, effective projection and visible support together. We compute the within-location standard deviation (SD) and 90th percentile (P90) of reconstruction errors, then average over the $99$ multi-observation locations. At $2$A+$1$S, SkyVGGT's satellite SD/P90 are $0.83/4.83$~m and common metric SD/P90 are $0.63/8.44$~m. Independent expert reconstruction and registration gives $1.21/6.54$~m and $3.69/13.50$~m, respectively. Joint reconstruction improves both average accuracy and consistency across satellite observations.

\paragraph{Separating projection from appearance.}
At $20$ Seattle test locations, we fix texture, GSD and two aerial views, and vary satellite projection from $0^\circ$ to $30^\circ$. Across $260$ rendered observations, SkyVGGT's satellite-shape error on each projection's full visible support increases by $0.248$~m with joint input versus $1.760$~m with satellite-only input. The paired difference is $1.513$~m, with a $95\%$ location-bootstrap interval of $[0.773,2.247]$~m. This fixed-appearance test measures the joint-trained model's response to projection and visibility changes under each input mode.

Full experimental protocols and results, including implementation details, observation distributions, camera diagnostics, controlled-projection curves and failure cases, are provided in the supplementary material.

\section{Conclusion}\label{sec:conclusion}
\begin{samepage}
We introduced AeroSat3D and SkyVGGT for joint metric reconstruction from aerial and terrain-corrected satellite images. AeroSat3D extends Sat3D with paired aerial views and camera geometry, providing supervision in a shared metric frame and a benchmark for surface shape, cross-modal placement and absolute scale. By evaluating shape and placement separately, the benchmark exposes cross-modal inconsistencies even when each reconstructed surface is locally accurate. SkyVGGT combines modality-specific features, structured satellite geometry and a fitted bridge to recover both surfaces and aerial cameras in one metric scene. Seattle experiments demonstrate improved satellite geometry and common metric accuracy over direct point-cloud regression and independent expert reconstruction followed by registration. Evaluation across aerial view counts, repeated real satellite observations and controlled projection angles shows the value of complementary aerial evidence for satellite reconstruction and characterizes how joint-input gains vary with the available views. Together, these resources support urban reconstruction from complementary observations with different imaging geometries, acquisition dates and spatial coverage.
\par\end{samepage}

\label{page:maintext_end}
\section*{LLM Usage Statement}

We used GPT models to assist with manuscript drafting and editing, related literature and citation checking, code refinement, and planning and analysis of experiments and data processing. GPT models also provided feedback on the manuscript's structure and argumentation. The authors take full responsibility for all submitted content, regardless of any use of large language models or other AI tools.

{\small
\bibliographystyle{ieeenat_fullname}
\bibliography{references}
}

\onecolumn
\setcounter{section}{0}
\setcounter{figure}{0}
\setcounter{table}{0}
\setcounter{equation}{0}
\renewcommand{\theHsection}{supp.\arabic{section}}
\renewcommand{\theHtable}{supp.\arabic{table}}
\renewcommand{\theHfigure}{supp.\arabic{figure}}
\renewcommand{\theHequation}{supp.\arabic{equation}}
\renewcommand{\thetable}{S\arabic{table}}
\renewcommand{\thefigure}{S\arabic{figure}}
\renewenvironment{table*}[1][]{\begin{table}[H]}{\end{table}}
\renewenvironment{figure*}[1][]{\begin{figure}[H]}{\end{figure}}
\section*{Supplementary Material}
\noindent\textbf{Overview.} We describe AeroSat3D's paired geometry and Seattle site selection (Sec.~\ref{sec:supp_data}), then define the evaluation metrics and matched comparisons (Sec.~\ref{sec:supp_protocol}). We compare ways to reconstruct and align satellite surfaces (Sec.~\ref{sec:supp_controls}) and examine sensitivity to aerial view count, satellite acquisition and tilt (Sec.~\ref{sec:supp_observations}). Surface and camera errors (Sec.~\ref{sec:supp_diagnostics}) and Seattle reconstructions and failure cases (Sec.~\ref{sec:supp_gallery}) complement the aggregate results. Section~\ref{sec:supp_implementation} gives the training objective and optimization settings.

\section{Paired observations and geometric supervision}\label{sec:supp_data}
\paragraph{Aerial and satellite supervision.} Sat3D, introduced in MapLift~\cite{sat3d}, provides multi-date satellite imagery, ground sampling distance (GSD) and pixel-aligned 3D labels that account for the displacement of elevated surfaces. AeroSat3D extends Sat3D with perspective aerial views rendered at the same sites in Google Earth Studio~\cite{earthstudio}, together with camera poses and depth maps for joint reconstruction.

We vary the aerial viewpoints and fields of view at each location. COLMAP~\cite{colmap_sfm,colmap_mvs} recovers cameras and depths. We mask sky, filter depths by agreement with DA3~\cite{depthanything3}, and register the aerial and satellite surfaces in the first aerial camera frame. Screening for scene changes, geometric inconsistencies and image quality leaves $22{,}233$ real satellite images.

\paragraph{Geographic split.} The median site has $29$ aerial views and $12$ real satellite observations (Table~\ref{tab:compact_inventory}). Training also uses synthetic satellite views from Sat3D ($10$ per site in the collection). In the three source cities, spatial guards exclude $72$ boundary sites and frames that cross protected regions. All $437$ Seattle sites were held out from training and validation.

\begin{table*}[t]\centering\small\setlength{\tabcolsep}{4pt}
\caption{Paired inventory, geographic split and geometric agreement. Counts precede split-specific frame filtering. Coverage is the median valid satellite pixel fraction after tree masking. Distances are city medians of location-level median point-to-mesh distances before and after registration.}\label{tab:compact_inventory}
\begin{tabular}{@{}lrrrrrrr@{}}\toprule
City & Locations & Aerial RGB & Real satellite RGB & Train / val / test & Coverage (\%) & Initial (m) & Registered (m)\\\midrule
New York & 470 & 15,235 & 6,068 & 424 / 24 / 0 & 93.33 & 0.584 & 0.325\\
Chicago & 492 & 15,355 & 6,776 & 446 / 25 / 0 & 90.76 & 0.638 & 0.241\\
San Francisco & 439 & 12,576 & 5,149 & 388 / 22 / 0 & 91.25 & 2.377 & 0.278\\
Seattle & 437 & 14,939 & 4,240 & 0 / 0 / 100 & 85.95 & 1.523 & 0.410\\
\midrule
All & 1,838 & 58,105 & 22,233 & 1,258 / 71 / 100 & 90.90 & 0.848 & 0.302\\
\bottomrule\end{tabular}\par\smallskip
{\footnotesize In the dataset comparison in the main paper, AerialMegaDepth counts renderings across $137$ sites~\cite{aerialmegadepth}, CrossGeo counts two image uses per modality per sample ($46{,}302$ samples)~\cite{cross3r}, and Sky2Ground uses $1{,}200$ aerial and $120$ synthetic satellite views per site ($51$ sites)~\cite{sky2ground}.}
\end{table*}

\paragraph{Choosing the Seattle benchmark.} To include difficult geometry in the main comparison, we selected sites before training using height, horizontal displacement and aerial covisibility. We took the $95$th percentiles of height and displacement in each site's median-tilt satellite image, and $1$ minus its median positive aerial covisibility. We computed percentile ranks for each quantity against $1{,}401$ source-city sites and averaged the three ranks. Source-city tertiles gave $256/141/40$ Seattle sites of low, medium and high difficulty. Starting nearest each stratum's geographic median center, farthest-point sampling selected $20/40/40$ sites. The benchmark weights these $100$ sites equally across $881$ observations.

\paragraph{Effect of site selection.} The benchmark includes all $40$ high-difficulty sites ($40\%$ of the benchmark, $9.2\%$ of Seattle). SkyVGGT's mean satellite shape error at $2$A+$1$S is $3.846$ m on the benchmark. Weighting its three stratum means by their citywide frequencies gives $2.382$ m. Evaluating the same checkpoint on all $437$ sites and $4{,}240$ observations gives $2.430$ m ($2.010$ m on the other $337$ sites). Citywide aerial shape, satellite placement and common metric errors are $10.352$, $6.557$ and $7.145$ m, respectively.

\begin{figure*}[p]\centering
\begin{minipage}[c]{.51\linewidth}\centering
\includegraphics[width=\linewidth,trim=65bp 213bp 68bp 18bp,clip]{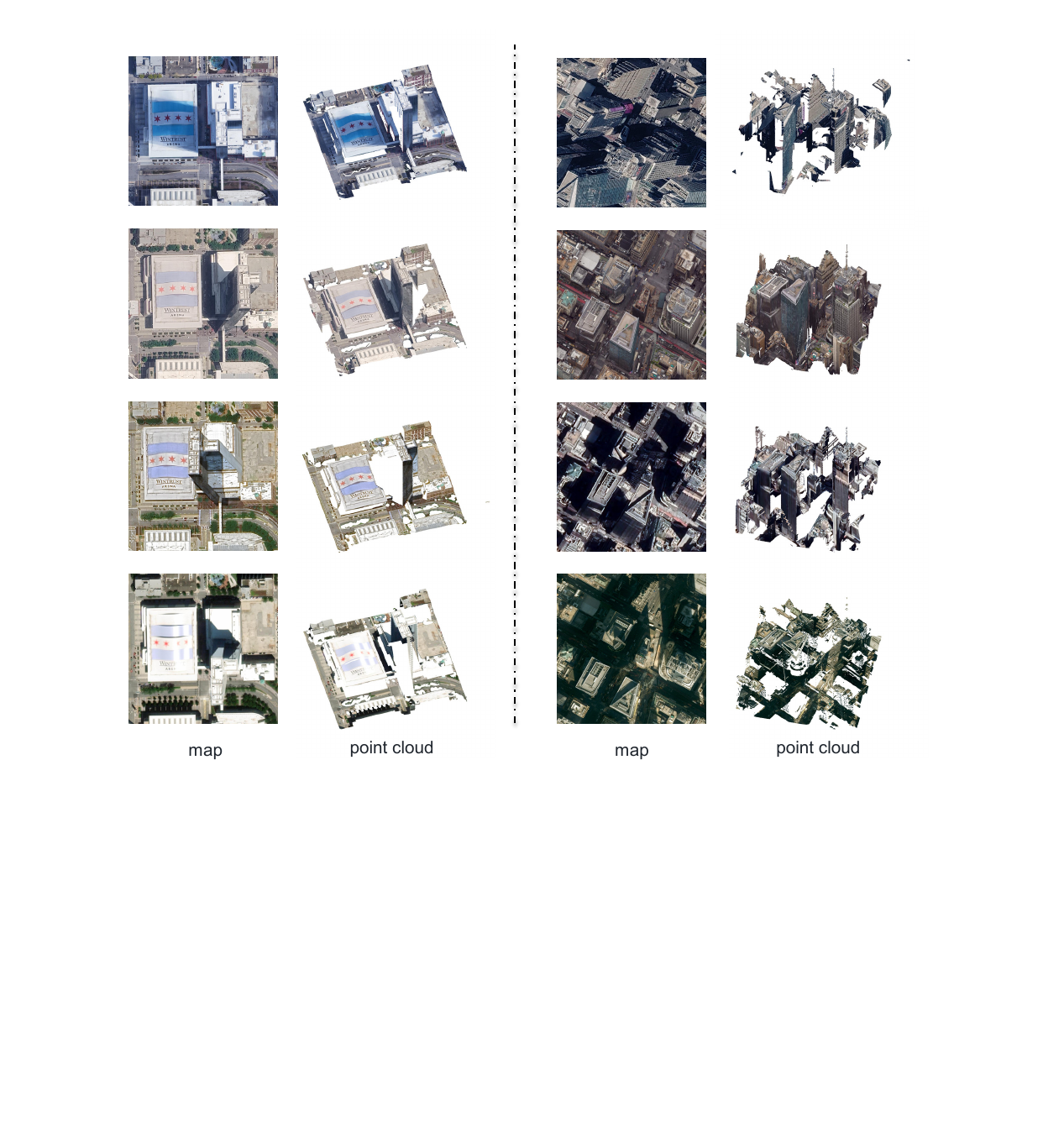}
\end{minipage}\hfill
\begin{minipage}[c]{.46\linewidth}\centering
\includegraphics[width=\linewidth,trim=84bp 51bp 59bp 24bp,clip]{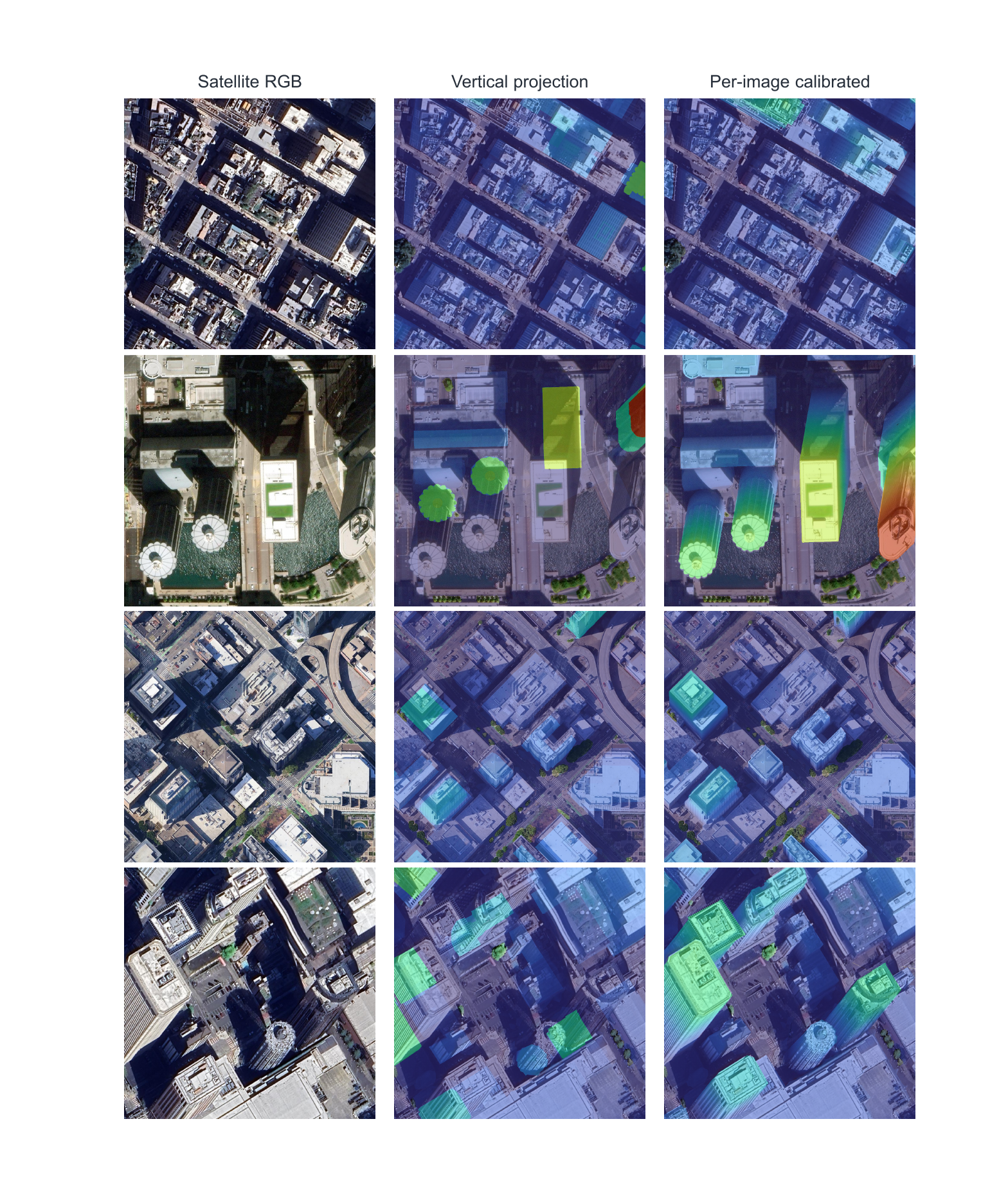}
\end{minipage}
\caption{Sat3D satellite observations and projection calibration. Each group on the left pairs repeated observations of one site with their RGB-colored surface point clouds. On the right, each row shows the satellite image, a vertical projection, and the per-image calibrated projection. Roof edges show how the tilt correction changes the placement of elevated surface labels relative to the imagery.}\label{fig:compact_calibration}
\end{figure*}

\clearpage
\paragraph{Why roof labels depend on viewing angle.} In an oblique satellite view, a roof appears displaced relative to the ground. Figure~\ref{fig:compact_calibration} shows how that shift affects its label. We render the same mesh at zero tilt, holding the ground plane, crop, GSD and tree mask fixed. In Table~\ref{tab:calibration_reference}, the $90$th-percentile shift of the same surface point is $11.01$ pixels in the low-height group and $61.60$ in the high group, at similar median tilts. Height and 3D differences compare surfaces assigned to the same valid pixel. Each city contributes two sites per height group and three observations per site spanning the tilt range. The groups use the $95$th percentile of non-tree height among pixels at least $3$ m above ground, with cutoffs at $20$ and $60$ m. We weight images equally for percentiles and average height differences first within each image.

\begin{table}[H]
\caption{Label discrepancies from the calibrated reference when only tilt is set to zero. Each height stratum contains $8$ sites and $24$ maps ($24$ sites and $72$ maps overall).}\label{tab:calibration_reference}
\centering\small
\setlength{\tabcolsep}{3pt}
\begin{tabular}{@{}lrrrr@{}}\toprule
Height & Tilt & Pixel displacement & $\Delta Z$ & $e_{\mathrm{3D}}$\\
 & Median ($^\circ$) & P90 (px) & MAE (m) & P90 (m)\\\midrule
Low & 11.1 & 11.01 & 0.62 & 3.93\\
Medium & 10.3 & 20.83 & 2.00 & 8.81\\
High & 10.0 & 61.60 & 12.26 & 41.84\\
\midrule
All & 10.2 & 28.43 & 4.96 & 13.25\\
\bottomrule\end{tabular}

\end{table}

\paragraph{Agreement with image correspondences.} For $50$ Chicago locations with reviewed projection parameters we also evaluate one real Google satellite image per location against RoMa correspondences to textured mesh renderings. On spatial blocks held out of the automatic fit, the frozen reviewed projection has a median reprojection residual of $1.46$ native pixels (median of location medians). For points above $10$ m, the corresponding residual is $2.17$ pixels across the $48$ locations with support.

\clearpage
\paragraph{Registration check.} After geographic initialization, point-to-plane ICP aligns the Google Photorealistic 3D Tiles reference mesh to the metric aerial reconstruction with scale fixed at $1$. This special case of a similarity transform uses voxel sizes of $3.0/1.5/0.75$ m and correspondence limits of $12/6/3$ m. For each location we withhold up to $20{,}000$ cropped aerial points from fitting and measure their Euclidean distances to the nearest mesh triangle. Median distance falls at $1{,}813$ of $1{,}838$ locations. The median across sites falls from $0.848$ to $0.302$ m, measuring cross-surface agreement (Table~\ref{tab:compact_inventory}).

\begin{figure*}[p]\centering
\includegraphics[width=\linewidth,trim=19bp 54bp 10bp 44bp,clip]{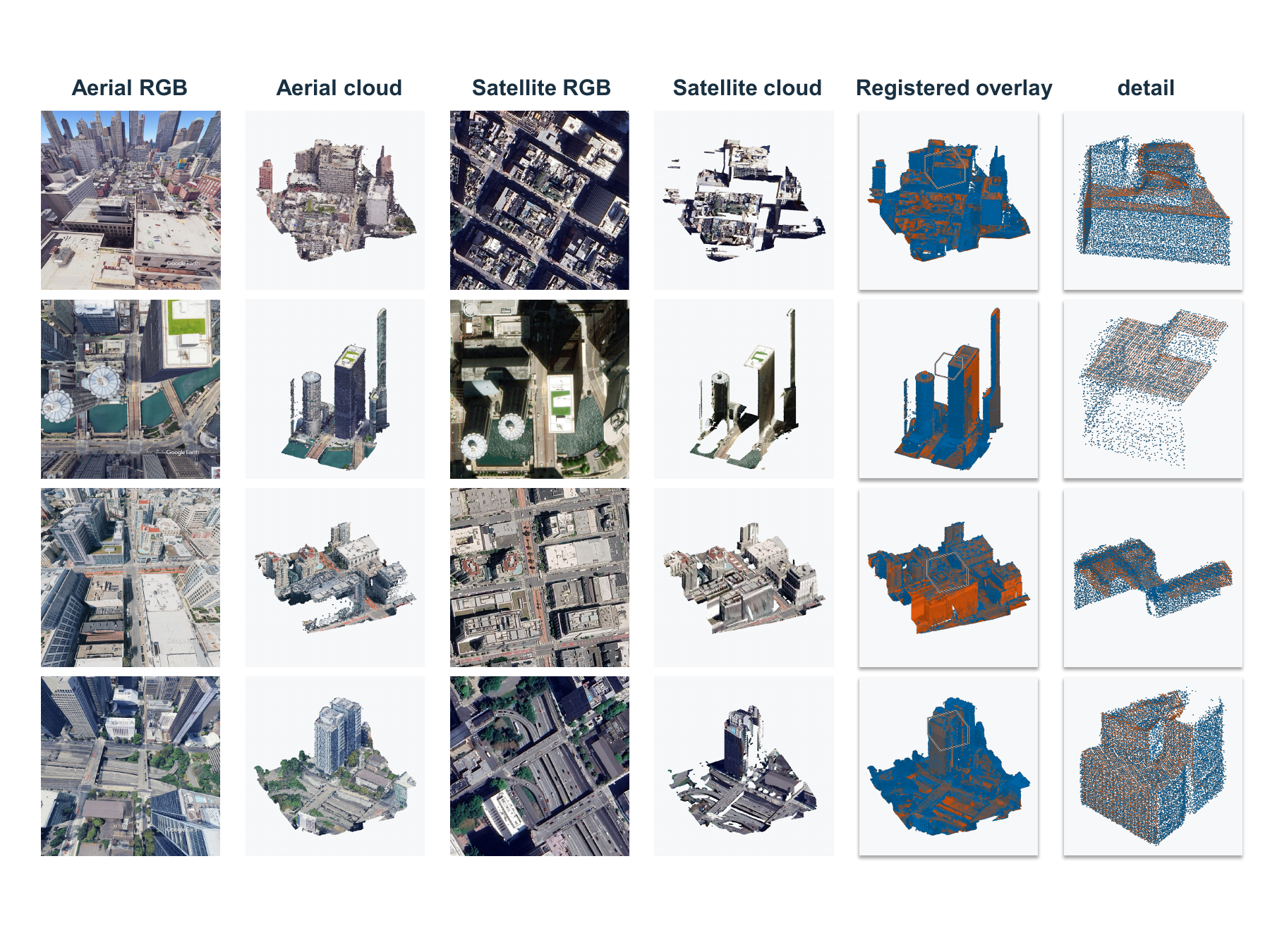}
\caption{AeroSat3D paired observations and point clouds. From top to bottom: New York site $30$, Chicago site $19$, San Francisco site $306$, and Seattle site $54$, with effective satellite tilts of $27.2^\circ$, $20.6^\circ$, $19.6^\circ$, and $24.8^\circ$, respectively. The first four columns show one aerial image, the fused multi-view aerial cloud, the paired satellite image, and its point cloud. The fifth overlays aerial points (blue) and satellite points (orange) in the common metric frame. The sixth enlarges the outlined elevated surface.}\label{fig:paired_clouds}
\end{figure*}

\paragraph{Dense aerial and satellite surfaces in a common frame.}
From the high-building stratum of the calibration audit, we select the real map with the largest effective tilt in each city. Figure~\ref{fig:paired_clouds} shows the registered supervision. The same roof edges appear in both clouds, while some facades visible from aerial views have little satellite support.

We backproject the filtered aerial depths using the estimated intrinsics and poses and invert the calibrated satellite projection at valid pixels. Both clouds share the same $184$ m square horizontal crop and are thinned to one observed point per $0.5$ m voxel. We apply no additional alignment for display. Inside each $46\times46\times30$ m detail volume, median satellite-to-aerial nearest-neighbour distances range from $0.31$ to $0.37$ m; in the reverse direction the range is $0.47$ to $1.06$ m. These local distances describe the displayed examples and depend on sampling and visibility.

\paragraph{Dataset release.} Following the practice used by AerialMegaDepth~\cite{aerialmegadepth}, we will release Google Earth Studio project files (\texttt{.esp}) for every scene. Researchers can use these files and our acquisition scripts with their own Earth Studio accounts to render the aerial RGB views along the recorded camera trajectories. Our assembly scripts will automatically pair those views and the aerial depth labels we provide with the corresponding Sat3D data to build the complete AeroSat3D dataset.

\clearpage
\section{Comparison protocol}\label{sec:supp_protocol}
\paragraph{Matching training exposure.} Each expert matches the joint model in training exposures to its modality ($432{,}000$ aerial or $172{,}800$ satellite). This takes $6000$ joint updates of $32$ groups, $6000$ updates for the aerial expert and $5400$ for the satellite expert. Loss weights and optimizer settings are given in Sec.~\ref{sec:supp_implementation}.

\paragraph{Shape, placement and metric scale.} A roof can have the correct shape and still lie in the wrong place relative to the aerial scene. $E_A$ and $E_S$ measure shape after fitting a separate similarity to each modality. $E_{S|A}$ applies the aerial fit to the satellite points, exposing placement error. $E_R$ keeps the predicted scale and fits one rigid transform, giving the two modalities equal weight. All methods use bilinearly sampled predictions at the same ground-truth-valid pixels on a $256\times256$ grid. We average observations within each site, then weight sites equally.

\paragraph{Registering the independent experts.} We match each aerial image to the satellite image with RoMa v2~\cite{romav2} (up to $5000$ matches per pair). After deduplication, three-point RANSAC~\cite{ransac} fits a positive-scale similarity between predicted point clouds ($5$ m threshold, at least $10$ inliers), followed by Huber refinement. Across all $881$ observations, the registered experts yield $9.852$ m common metric error and SkyVGGT yields $7.674$ m, with lower error at $76$ of $100$ sites.

\paragraph{Recovering metric scale.} Let $L=N\gamma$ be the map width in meters, $o_M$ the map center on the reference plane and $(R_0,t_0)$ the first aerial camera's extrinsics. We express a metric point $X^*$ in map and camera coordinates as
\[
Q^*=(X^*-o_M)/L,\qquad Y^*=(R_0X^*+t_0)/s_A.
\]
Here $s_A$ is the mean distance from valid aerial points to the first camera center. Three reweighted similarity fits~\cite{umeyama} on a $64\times64$ grid of predicted correspondences give $T(Q)=\alpha RQ+t$. Multiplying by $L/\alpha$ converts camera-frame lengths to meters. Relative scale error is $|\hat\sigma-s_A|/s_A$.

\paragraph{Height and displacement.} For a ground plane $z=ax+by+c$, $n_z=(1+a^2+b^2)^{-1/2}$. Normal height $h$ gives vertical height $h/n_z$ and vertical-height coefficient $q_v=n_zq$, preserving $hq=(h/n_z)q_v$. Starting from map grid $\beta$, set $Q_{xy}=\beta-hq$ when $Lh>1\,\mathrm{m}$ and $Q_{xy}=\beta$ otherwise. In both cases $Q_z=aQ_x+bQ_y+c+h/n_z$.

\paragraph{Computational cost.} SkyVGGT has $1.451$ billion parameters, of which $1.147$ billion are trainable. The $6000$ timed optimization steps on $6$ RTX 3090 GPUs consumed $69.2$ GPU-hours, with a peak allocation of $34.16$ GiB per GPU. Inference uses one RTX 3090 and one group of $512\times512$ inputs at a time. With one satellite image and $1/2/4/6$ aerial images, median forward times over $881$ runs per setting were $163/252/357/510$ ms, and peak allocations were $7.31/7.52/7.89/8.25$ GiB, respectively. Inference timings exclude input loading, export and scoring.

\section{Satellite surface shape and cross-modal placement}\label{sec:supp_controls}
Table~\ref{tab:compact_controls} compares ways to represent the satellite surface and place it in the aerial frame. The models share the training stream, initialization and frozen image encoder. The last two rows use the same height--displacement representation. One regresses the transform directly, the other fits it to predicted 3D correspondences.

\begin{table*}[t]\centering\small
\caption{Matched controls at $2$A+$1$S on the 100-site Seattle benchmark. Point errors are in meters, scale error in percent (lower is better). Bold and underline mark the best and second-best values, respectively.}\label{tab:compact_controls}
\begin{tabular}{@{}lrrrrr@{}}\toprule
Satellite prediction & $E_A$ $\downarrow$ & $E_S$ $\downarrow$ & $E_{S|A}$ $\downarrow$ & $E_R$ $\downarrow$ & Scale error (\%) $\downarrow$\\\midrule
Direct point-cloud regression & \underline{10.048} & 9.304 & 11.871 & 10.495 & \underline{3.40}\\
Surface + direct transform regression & 10.070 & \textbf{3.763} & \underline{8.407} & \underline{8.123} & \textbf{3.30}\\
SkyVGGT (surface + fitted transform) & \textbf{9.995} & \underline{3.846} & \textbf{7.567} & \textbf{7.674} & 3.64\\
\bottomrule\end{tabular}\end{table*}

Both structured models reduce satellite shape error from $9.304$ m to below $4$ m. With the surface representation fixed, fitting the transform lowers placement error $E_{S|A}$ from $8.407$ to $7.567$ m and common metric error $E_R$ from $8.123$ to $7.674$ m. Relative scale error rises to $3.64\%$, compared with $3.30\%$ for direct transform regression and $3.40\%$ for direct point regression. The direct transform head predicts log scale explicitly. SkyVGGT fits scale, rotation and translation jointly to $64\times64$ predicted point pairs and recovers metric scale as $\hat\sigma=L/\alpha$. The scale metric scores this scalar alone, whereas $E_R$ measures 3D point positions in both modalities at the predicted scale.

\clearpage
\section{Joint-input gains and sensitivity to satellite observations}\label{sec:supp_observations}
\paragraph{Which modality benefits from additional views?} Relative to the exposure-matched experts in Table~\ref{tab:compact_joint}, increasing the aerial count from $1$ to $6$ raises the satellite shape gain from $17.00\%$ to $32.05\%$. The aerial gain is largest with one view and falls from $11.05\%$ to $0.12\%$. The last two columns compare input modes of the same joint model, which always saw aerial images during training.

\begin{table}[H]\centering\small\setlength{\tabcolsep}{3pt}
\caption{Joint shape gains (\%) using $1$ satellite image and the indicated aerial count. Positive gains denote reductions in location-equal shape error relative to the indicated baseline.}\label{tab:compact_joint}
\begin{tabular}{@{}lrrrr@{}}\toprule
& \multicolumn{2}{c}{Gain vs.\ experts (\%)} & \multicolumn{2}{c}{Gain vs.\ solo (\%)}\\\cmidrule(lr){2-3}\cmidrule(l){4-5}
Views & Aerial & Satellite & Aerial & Satellite\\\midrule
1 & 11.05 & 17.00 & 12.86 & 37.68\\
2 & 5.40 & 24.42 & 4.93 & 43.26\\
4 & 0.82 & 30.63 & 0.50 & 47.92\\
6 & 0.12 & 32.05 & 0.48 & 48.99\\
\bottomrule\end{tabular}\end{table}

\paragraph{Changing the satellite acquisition.} With the aerial pair fixed, Table~\ref{tab:dual_observation_variation} measures how reconstruction varies across real satellite images of the same site. The within-site standard deviation of common metric error averages $0.63$ m for SkyVGGT and $3.69$ m for the registered experts. Individual observations can depart from the site average: adding the aerial pair reduces mean satellite shape error at every site, but increases it on $15$ of $881$ observations, including the example in Fig.~\ref{fig:failure_cases}a.

\begin{table*}[t]
\caption{\textbf{Sensitivity to real satellite observations.} Fixed $2$A+$1$S over the same $881$ observations. Population SD and empirical P90 are computed within each of the $99$ multi-observation locations, then averaged with equal location weights. Errors are in meters ($\downarrow$). U denotes unsupported metric scale. Bold and underline mark the best and second-best values.}\label{tab:dual_observation_variation}
\centering\small\setlength{\tabcolsep}{3pt}
\begin{tabular}{@{}lrrrr@{}}\toprule
Model & SD$(E_S)$ $\downarrow$ & P90$(E_S)$ $\downarrow$ & SD$(E_R)$ $\downarrow$ & P90$(E_R)$ $\downarrow$\\\midrule
VGGT-$\Omega$~\cite{omega} & 1.84 & 10.40 & U & U\\
$\pi^3$~\cite{pi3} & 1.66 & 11.30 & U & U\\
VGGT~\cite{vggt} & 3.08 & 13.29 & U & U\\
DA3~\cite{depthanything3} & 2.75 & 13.58 & U & U\\
MapAnything~\cite{mapanything} & 1.61 & 11.88 & 2.53 & 116.08\\
AerialMegaDepth--DUSt3R~\cite{aerialmegadepth,dust3r} & 1.93 & 11.51 & U & U\\
\midrule
Independent experts + registration & 1.21 & 6.54 & 3.69 & 13.50\\
\midrule
Direct point-cloud regression & 0.97 & 10.48 & 0.75 & 11.40\\
Direct transform regression & \textbf{0.82} & \textbf{4.72} & \underline{0.69} & \underline{8.96}\\
\textbf{SkyVGGT} & \underline{0.83} & \underline{4.83} & \textbf{0.63} & \textbf{8.44}\\
\bottomrule\end{tabular}
\end{table*}

\begin{figure*}[t]\centering
\includegraphics[width=.86\linewidth]{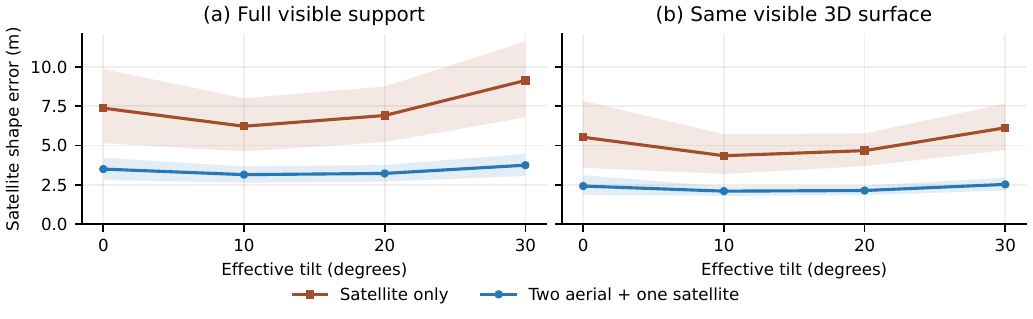}
\caption{Satellite shape error by projection angle. The left panel scores all valid pixels visible at each angle. The right tracks the same 3D points visible in all $13$ projections. Each surface set has its own similarity alignment. Shading gives pointwise $95\%$ location-bootstrap intervals for the means.}\label{fig:controlled_projection}
\end{figure*}

\paragraph{Varying tilt at fixed appearance.} Real acquisitions can differ in illumination, projection direction and which surfaces are visible. To examine tilt at fixed appearance, we hold texture, GSD and both aerial images fixed at $20$ Seattle sites. Each site contributes one vertical satellite rendering and four azimuths at each of $10^\circ$, $20^\circ$ and $30^\circ$, for $260$ observations. Figure~\ref{fig:controlled_projection} compares joint and satellite-only input to the same model, first on the surfaces visible at each tilt and then on points visible at every tilt. Each curve averages azimuths within site and weights sites equally.

\clearpage

From $0^\circ$ to $30^\circ$, error on the full visible surface increases by $0.248$ m with joint input and $1.760$ m with satellite input alone. The paired difference in these increases is $1.513$ m ($95\%$ interval $[0.773,2.247]$ m, $10{,}000$ site resamples). On the points visible at every angle, the paired difference is smaller, $0.496$ m ($[-0.528,1.449]$ m). The full-surface result includes changes in visibility. For the fixed surface, the interval includes zero.

\section{Surface and camera errors on the Seattle test set}\label{sec:supp_diagnostics}
Horizontal displacement is harder to estimate on elevated surfaces. At $2$A+$1$S the mean displacement error is $1.067$ m across all valid pixels (Table~\ref{tab:dual_diagnostics}) and $1.843$ m for pixels more than $3$ m above the reference ground plane (Table~\ref{tab:dual_elevated}). Both measurements use the same Seattle observations.

\begin{table*}[t]
\caption{SkyVGGT local geometry, metric scale and aerial camera diagnostics across $881$ observations. Height is mean absolute error and displacement is endpoint error in the native local frame; $q$ uses its Euclidean error. Scale and focal errors are relative. U marks pairwise camera errors that require more than one aerial view.}\label{tab:dual_diagnostics}
\centering\small\setlength{\tabcolsep}{3pt}
\begin{tabular}{@{}lrrrrrrr@{}}\toprule
Input & Height (m) & Displacement (m) & $q$ error & Scale (\%) & Rotation ($^\circ$) & Translation (m) & Focal (\%)\\\midrule
1A+1S & 4.514 & 1.182 & 0.094 & 4.751 & U & U & 1.837\\
2A+1S & 4.212 & 1.067 & 0.083 & 3.644 & 0.846 & 7.378 & 1.694\\
4A+1S & 4.031 & 1.023 & 0.079 & 3.292 & 0.757 & 7.779 & 1.393\\
6A+1S & 3.992 & 1.018 & 0.078 & 3.426 & 0.759 & 6.418 & 1.319\\
\bottomrule\end{tabular}
\end{table*}

As the aerial count rises from $1$ to $6$, mean displacement error falls from $1.182$ to $1.018$ m over the full surface. Focal length is scored per image. Rotation and translation are scored per camera pair, so the set of pairs changes with the view count.

\begin{table*}[t]
\caption{SkyVGGT on elevated pixels with reference height above $3$ m; errors in meters. Shape and placement reuse full-support transforms.}\label{tab:dual_elevated}
\centering\small\setlength{\tabcolsep}{3pt}
\begin{tabular}{@{}lrrrr@{}}\toprule
Input & Shape & In aerial frame & Height & Displacement\\\midrule
1A+1S & 5.357 & 10.446 & 5.953 & 2.046\\
2A+1S & 4.888 & 8.641 & 5.359 & 1.843\\
4A+1S & 4.453 & 7.550 & 4.937 & 1.737\\
6A+1S & 4.359 & 6.883 & 4.836 & 1.720\\
\bottomrule\end{tabular}
\end{table*}

\clearpage
\begin{landscape}
\section{Seattle reconstructions and failure cases}\label{sec:supp_gallery}
Figures~\ref{fig:gallery_one} and~\ref{fig:gallery_two} show where each method places the satellite surface after alignment using aerial points alone. The figures show six medium- and six high-difficulty Seattle sites. The main benchmark averages over all $100$ sites.

\begin{figure*}[p]\centering
\includegraphics[page=1,width=\linewidth,height=5.45in,keepaspectratio]{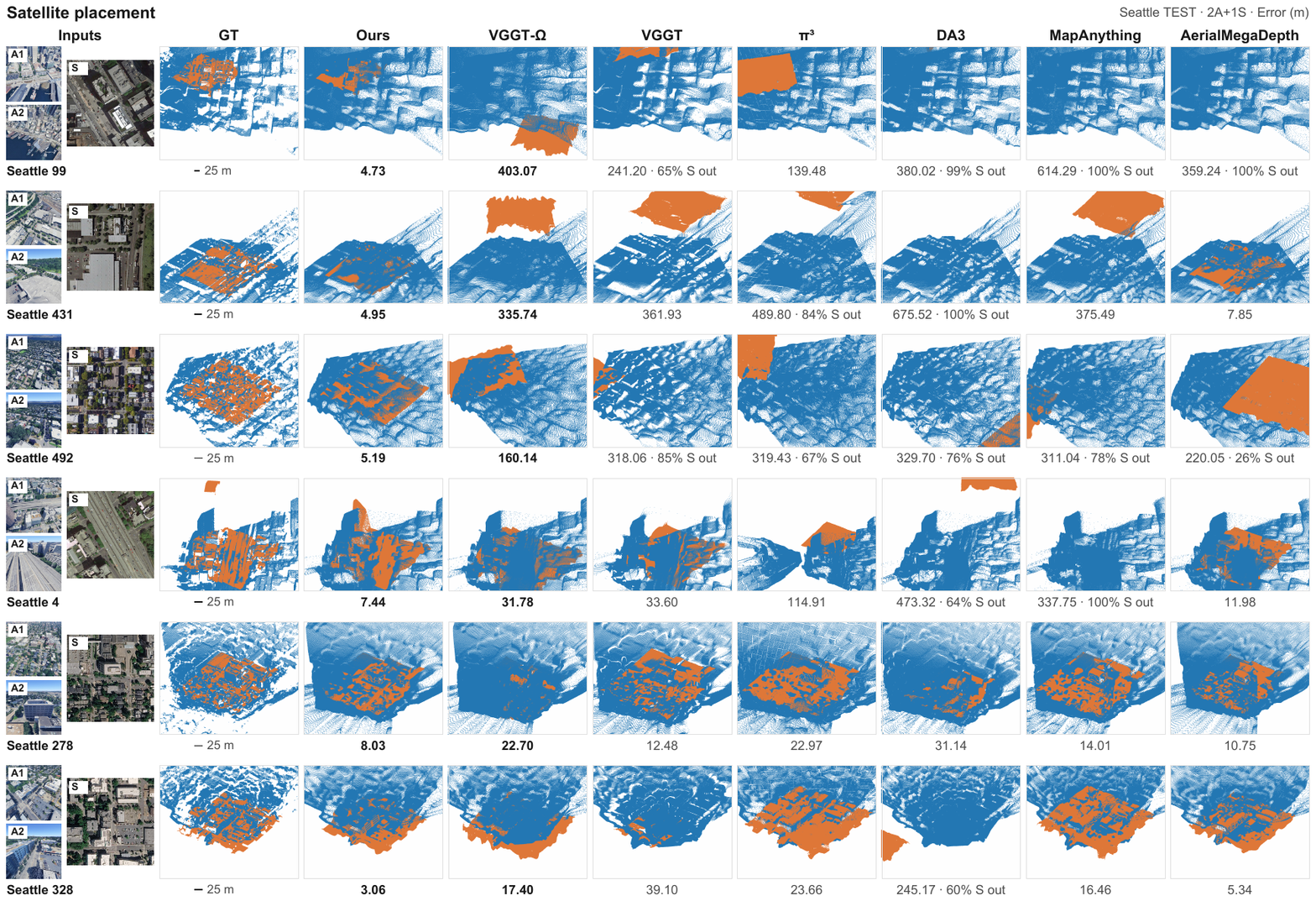}
\caption{Satellite placement at six medium-difficulty Seattle sites. Each row uses the same two aerial images (A1, A2), satellite image (S), viewpoint and physical scale across methods. Blue denotes aerial points and orange denotes satellite points. Values below predictions give $E_{S|A}$ in meters. Where shown, “S out” is the percentage of satellite points outside the displayed frame.}\label{fig:gallery_one}
\end{figure*}

\clearpage
\begin{figure*}[p]\centering
\includegraphics[page=2,width=\linewidth,height=6.0in,keepaspectratio]{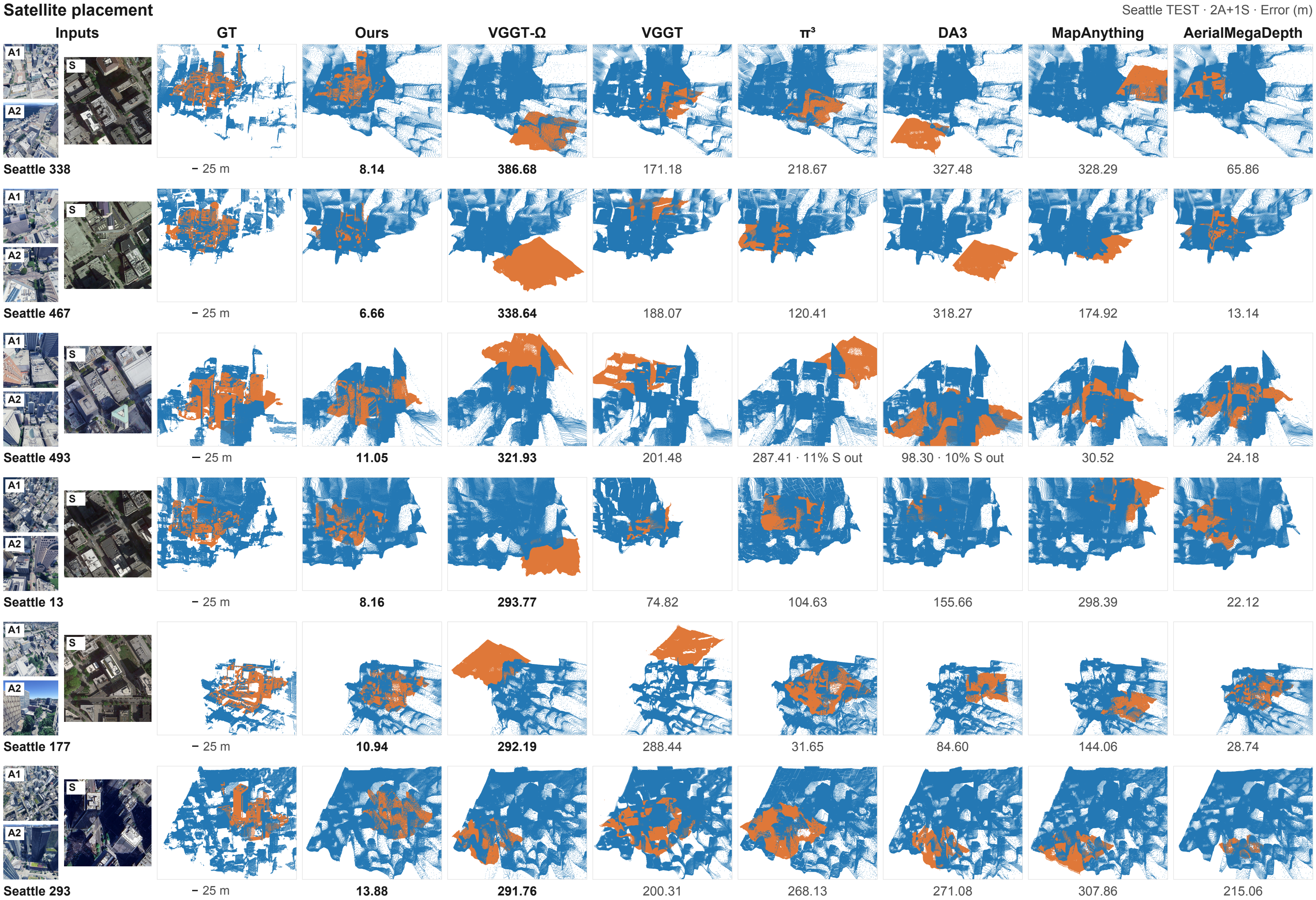}
\caption{Satellite placement at six high-difficulty Seattle sites, using the inputs, alignment and color convention of Fig.~\ref{fig:gallery_one}. The reference column (GT) shows where the satellite surface lies relative to the aerial reconstruction. Each scale bar spans $25$ m.}\label{fig:gallery_two}
\end{figure*}

\clearpage
\paragraph{Joint local shape.} Figures~\ref{fig:local_shape_one} and~\ref{fig:local_shape_two} show how well both surfaces retain their shape after a shared alignment. We selected these observations using joint and satellite shape errors and visual inspection of the reconstructed structures.

\begin{figure*}[p]\centering
\includegraphics[page=1,width=\linewidth,height=5.45in,keepaspectratio]{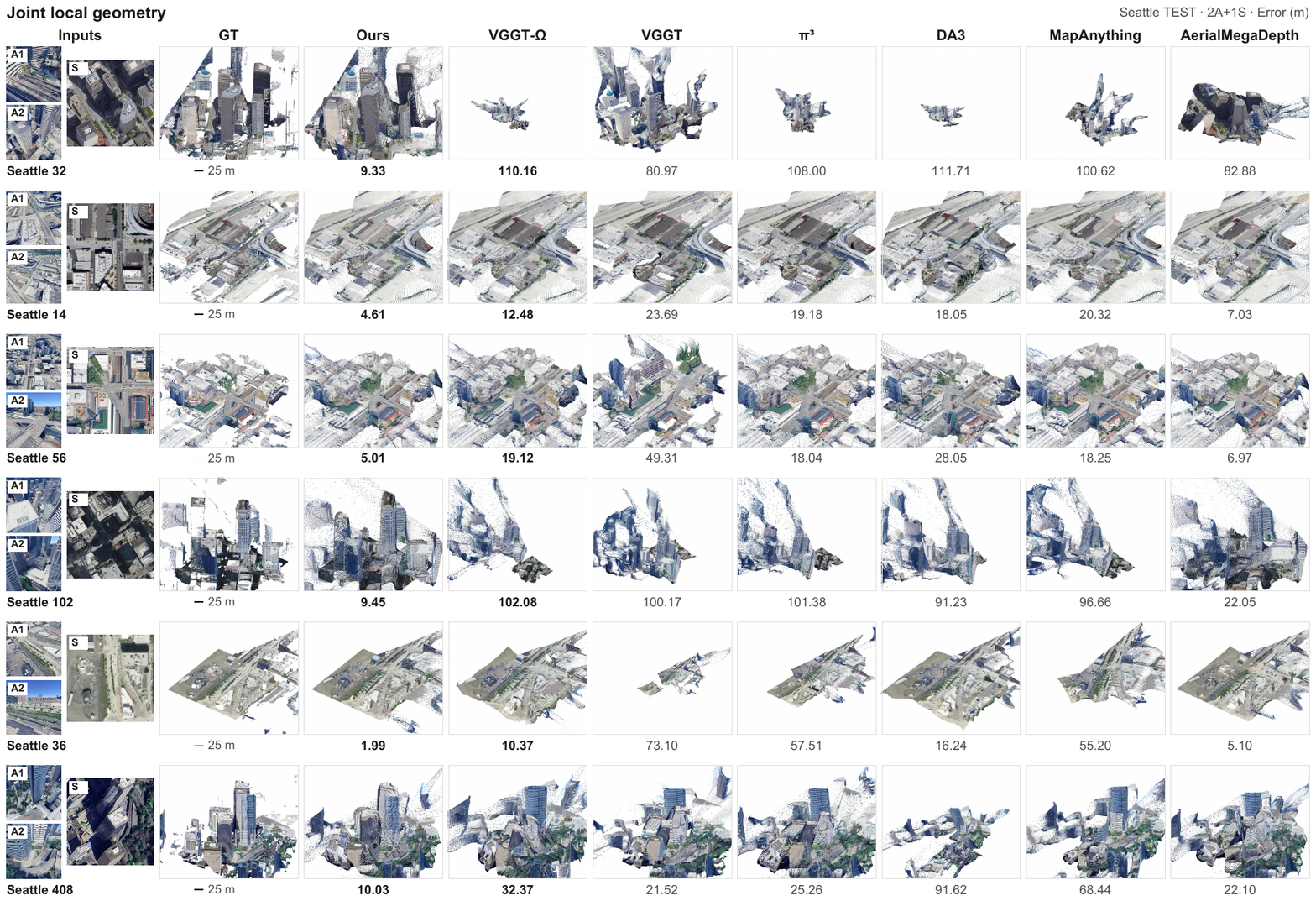}
\caption{Joint local geometry at six Seattle sites. For each prediction, a single similarity transform aligns the aerial and satellite points to the reference, giving each modality equal weight. Values are mean 3D point errors in meters with the same modality weighting. Point colors come from the input images.}\label{fig:local_shape_one}
\end{figure*}

\clearpage
\begin{figure*}[p]\centering
\includegraphics[page=2,width=\linewidth,height=6.0in,keepaspectratio]{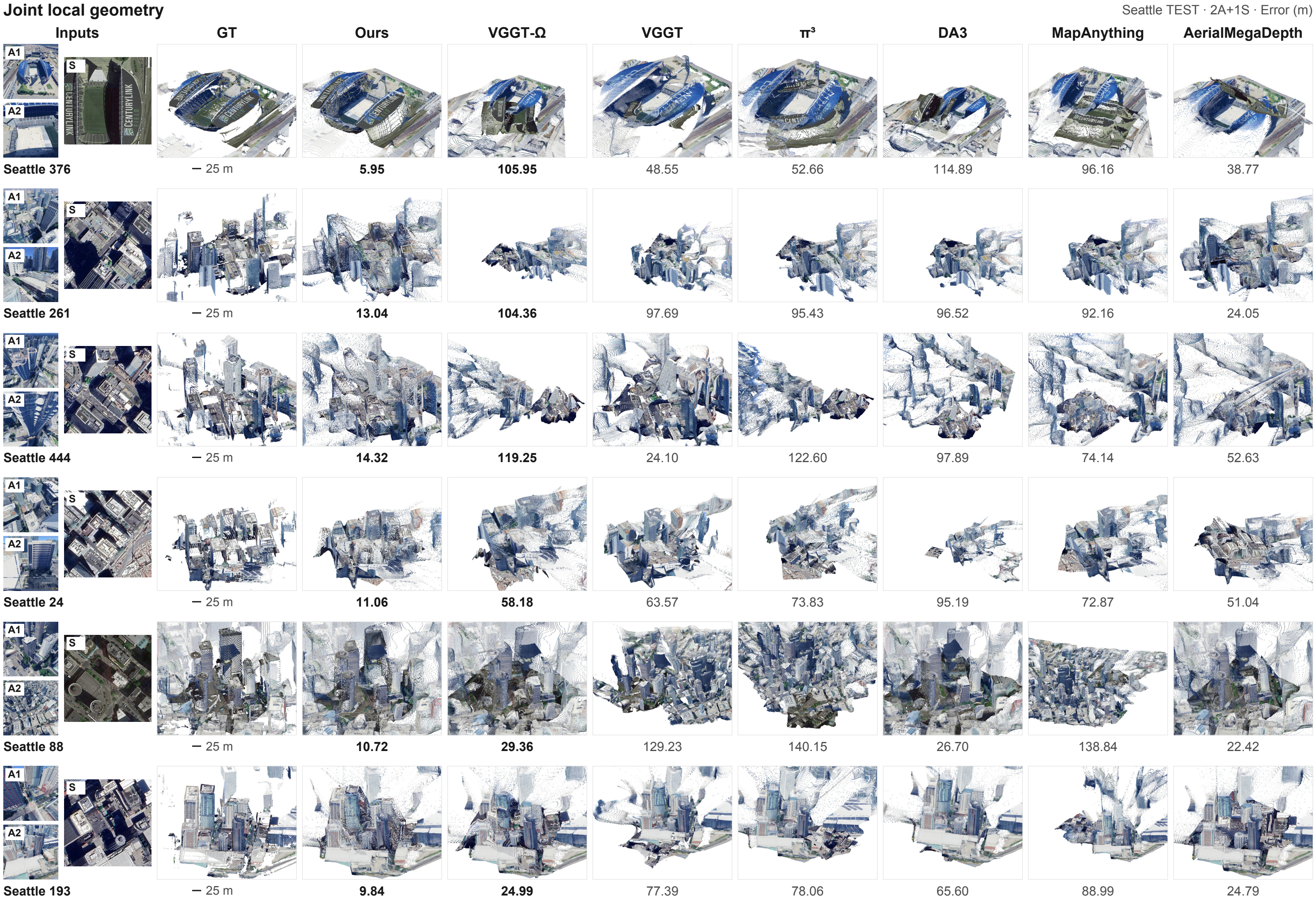}
\caption{Six additional Seattle sites under the joint alignment in Fig.~\ref{fig:local_shape_one}. All methods in a row share the inputs, viewpoint and physical scale. Compare the roof outlines and the relative heights of neighboring buildings with the reference column.}\label{fig:local_shape_two}
\end{figure*}

\end{landscape}

\subsection{Failure cases with joint input}
\begin{figure*}[t]\centering
\includegraphics[width=.98\linewidth]{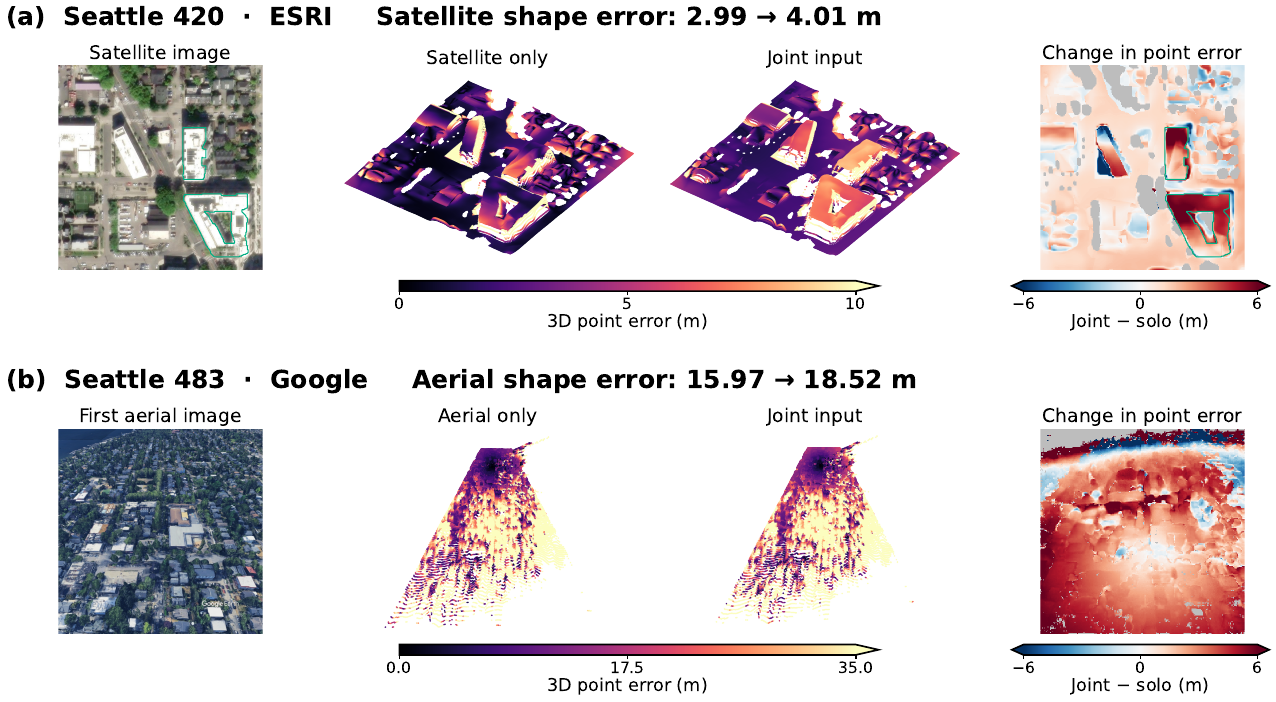}
\caption{Seattle observations with the largest increase in each shape error. The middle columns color predicted clouds by 3D point error, using each prediction's evaluation similarity fit and the same valid points, viewpoint and color scale within a row. The right column shows joint minus single-modality error at the corresponding pixels of the image on the left. Red marks an increase and gray marks pixels without valid reference points. Green outlines in (a) mark surfaces above $20$ m. In (b) both aerial views contribute to the clouds and means.}\label{fig:failure_cases}
\end{figure*}

Across $881$ paired observations, adding the other modality increases satellite shape error in $15$ observations and aerial shape error in $217$. Figure~\ref{fig:failure_cases} shows the largest increase in meters for each metric. Both comparisons use the same SkyVGGT weights.

\paragraph{Satellite shape on elevated surfaces.} At site $420$, adding the aerial pair raises mean satellite shape error from $2.986$ to $4.008$ m. The triangular roof at the lower right of panel (a) stands out in the error-change map. Across valid points more than $20$ m above ground, mean error rises from $3.607$ to $7.424$ m, with increases at $97.4\%$ of these points.

\paragraph{Degradation across both aerial views.} At site $483$, adding the satellite image raises mean aerial shape error from $15.965$ to $18.520$ m. Under the whole-aerial-cloud fits, mean error increases both inside the satellite footprint ($7.824$ to $10.246$ m) and outside it ($29.186$ to $31.956$ m). Error increases at $89.5\%$ of valid points across the aerial pair. Panel (b) shows the change in the first view.

\section{Training objective and optimization}\label{sec:supp_implementation}

\begin{table*}[t]\centering\small
\caption{Effective loss weights. Joint inputs use all three groups. Aerial-only inputs use the aerial group. Each term listed in a row receives the stated weight.}\label{tab:training_losses}
\begin{tabular}{@{}lllr@{}}\toprule
Group & Loss term & Formulation & Weight\\\midrule
Aerial & Native objective & VGGT-$\Omega$~\cite{omega} & $1$\\
 & Auxiliary pointmap & Charbonnier & $5$\\
 & Consistency with detached native points & Charbonnier & $0.5$\\
 & Surface normals & $1-\hat n\cdot n^*$ & $2$\\
\midrule
Satellite & Local points $Q$, shared points $Y$ & Charbonnier & $15$\\
 & Height, displacement, placed points $T(Q)$ & Charbonnier & $7.5$\\
 & Projection coefficient $q$ & SmoothL1 & $1.5$\\
 & Normals of $Q$ and $Y$ & $1-\hat n\cdot n^*$ & $3$\\
\midrule
Bridge & Full-grid point consistency & Charbonnier, $T(Q)-Y$ & $0.5$\\
 & Rotation & $\|R-R^*\|_F^2/9$ & $0.2$\\
 & Translation & Charbonnier & $1$\\
 & Log scale & SmoothL1, $\log\alpha-\log\alpha^*$ & $0.2$\\
\bottomrule\end{tabular}\end{table*}

\paragraph{Loss definitions.} Charbonnier uses $\rho(r)=\sqrt{r^2+10^{-6}}-10^{-3}$ and SmoothL1 has threshold $1$. Normals are computed from adjacent point triples. Supervised pixel losses average over coordinates and valid pixels per frame, then over frames and input groups. Full-grid consistency uses every pixel. Transform losses average over groups.

\paragraph{Native objective.} Camera, depth, point and track losses each have weight $5$ and retain their native reductions. Within the camera loss, translation, rotation, focal length and relative pose use weights $2/1/1/1$. Depth and point losses weight absolute and relative errors by $1/0.2$; the depth log-confidence term has weight $0.2$.

\paragraph{Optimization.}
AdamW uses learning rates of $2\times10^{-5}$ for pretrained layers and $2\times10^{-4}$ for new modules, with weight decay $0.01$, gradient clipping at $1$, and $300$ warmup steps followed by cosine decay to $10\%$ of peak. Native depth unprojection uses ground-truth intrinsics for the first $60\%$ of training.

\label{page:supplement_end}

\end{document}